\documentclass[11pt,a4paper]{article}
\usepackage[T1]{fontenc}
\usepackage[utf8]{inputenc}
\usepackage{lmodern}
\usepackage[margin=25mm]{geometry}
\usepackage{amsmath,amssymb}
\usepackage{graphicx,etoolbox}
\usepackage{booktabs,longtable,multirow}
\usepackage{subcaption}
\usepackage[authoryear,longnamesfirst]{natbib}
\usepackage[hidelinks]{hyperref}

\DeclareUnicodeCharacter{00B1}{\ensuremath{\pm}}
\AtBeginEnvironment{tabular}{\small\setlength{\tabcolsep}{4pt}}

\title{Graph Neural Network-based Quantification of the Reserve Capacity of Steel Beams}
\author{Sergei Garmaev\textsuperscript{1}, Yasser El Kouhen\textsuperscript{1}, Tianyu Gu\textsuperscript{2},\\
Dimitrios Lignos\textsuperscript{2} and Olga Fink\textsuperscript{1}\thanks{Corresponding author. ORCID \href{https://orcid.org/0000-0002-9546-1488}{0000-0002-9546-1488}.}\\[0.7em]
\small\textsuperscript{1}Intelligent Maintenance and Operations Systems Laboratory, EPFL, Lausanne, Switzerland\\
\small\textsuperscript{2}Resilient Steel Structures Laboratory, EPFL, Lausanne, Switzerland}
\date{}

\begin{document}
\maketitle

\begin{abstract}
Steel structures are prone to inelastic local instabilities that cause deterioration in their strength and stiffness. To inform decisions on whether deformed steel members can remain in service in the aftermath of extreme events, this work develops a deep learning-based framework that quantifies the reserve capacity of hot-rolled wide-flange steel beams directly from point cloud data capturing their deformed shapes due to local buckling. A dataset of wide-flange steel beams under monotonic and cyclic loading is generated via physics-based continuum finite element simulations, comprising 14,921 point cloud samples with reserve capacity annotations. The primary failure mode of the steel beams is inelastic local buckling. Geometric feature engineering, including curvature-based descriptors sensitive to local buckling, is used to enhance the structural representation. Several graph neural network architectures are evaluated on the task of predicting the reserve capacity, demonstrating reliable estimates of the reserve capacity with a mean prediction error of only 0.6\% for beams with reserve capacities above 40\% relative to their peak resistance. To enable reliable decisions regarding structural repairs, the predictive uncertainty is quantified by modeling both aleatoric and epistemic components: aleatoric uncertainty is learned through an auxiliary variance prediction, and epistemic uncertainty is captured using an ensemble of independently trained models. Overall, the presented work demonstrates that the reserve capacity of steel beams can be accurately inferred from geometric data alone, paving the way for automated, data-driven assessment methods that facilitate the inspection of steel structures.
\end{abstract}




\section{Introduction}

\begin{figure}
    \centering
    \includegraphics[width=0.7\linewidth]{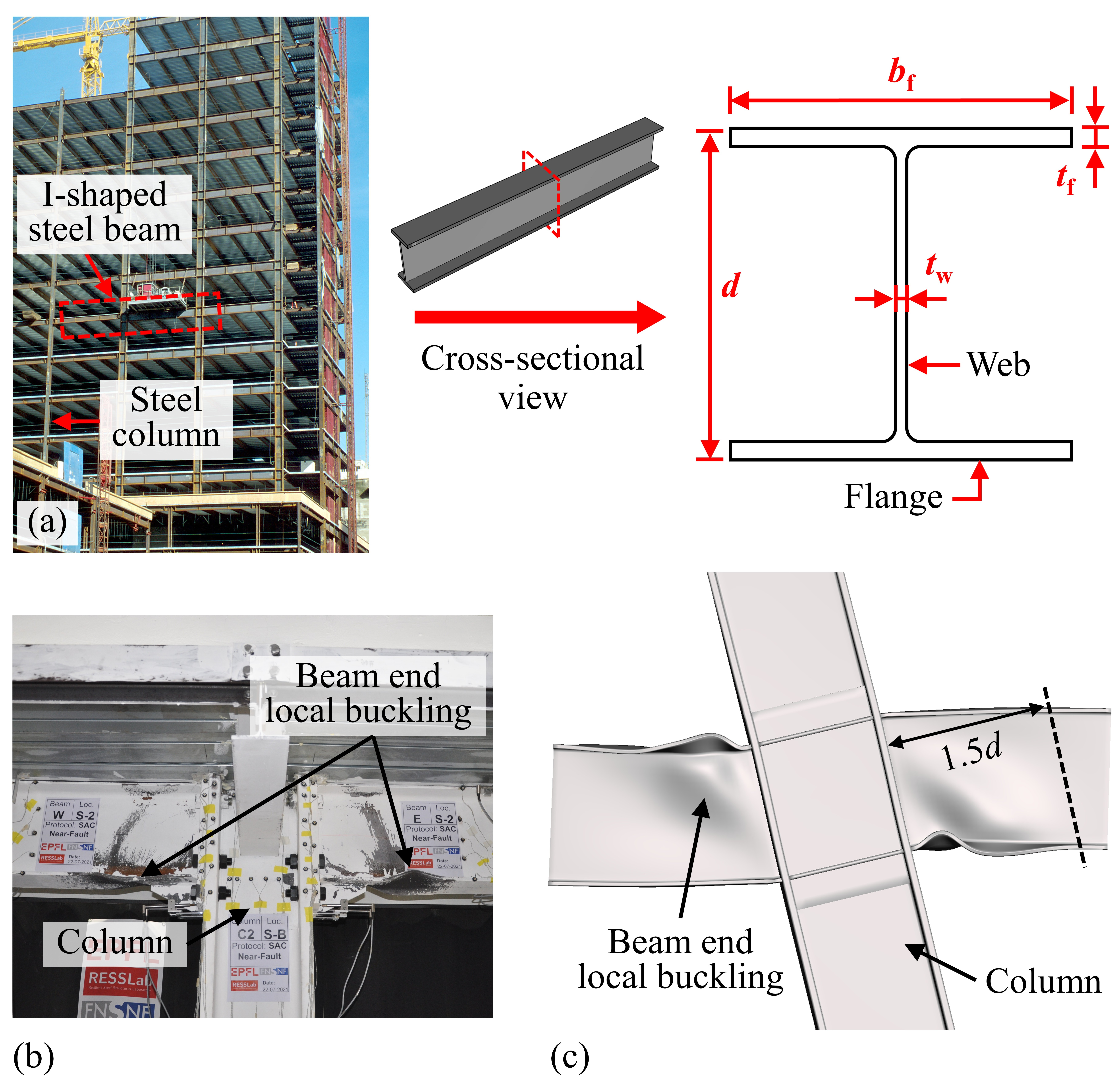}
    \caption{Schematical representation of steel frame buildings and their beam-to-column connections while exhibiting inelastic deformations: (a) steel MRF with wide-flange beam-columns and their cross-sectional geometry (image courtecy of Prof. M. Engeldhardt, University of Texas, Austin); (b) beam local buckling observed in laboratory experiment (image courtecy of Prof. D. Lignos \cite{el2025full}); (c) beam local buckling obtained from numerical simulation.}
    \label{fig:intro}
\end{figure}

Steel structures and their members may exhibit inelastic local buckling under extreme loading, compromising their load-carrying capacity. Fracture is another potential failure mode that may act synergistically with local buckling in regions of high inelastic deformation, but it is outside the scope of this study. Steel moment-resisting frames (MRFs), illustrated in Figure~\ref{fig:intro}(a), commonly feature hot-rolled wide-flange steel beams and columns. This study focuses specifically on hot-rolled wide-flange steel beams. Due to the moment gradient under lateral loading, local buckling typically initiates at beam and/or column ends, as illustrated for a beam-to-column connection in Figures~\ref{fig:intro}(b) and (c). Tests of beams under non-uniform bending place local buckling within 1.0$d$ to 1.5$d$ of member ends \cite{d2012ultimate}. Full-scale tests of cyclically loaded moment connections likewise show local buckling near beam ends \cite{skiadopoulos2023full}. Related studies examine the rotation capacity of cyclically loaded I-beams \cite{suzuki2024rotation} and cyclic instability of reduced-beam-section connections \cite{uang2021cyclic}. Validated simulations indicate that, depending on cross-sectional slenderness, plasticity may extend to approximately 2.0$d$, where $d$ denotes the cross-sectional depth shown in Figure~\ref{fig:intro}(a) \cite{gu2025steel}. Characterizing these localized deformation zones is essential for quantifying the reserve capacity of steel members and developing data-driven approaches that support post-event repairability and functionality recovery \cite{blowes2023risk}.

Timely and reliable post-event damage inspection is essential for determining whether steel members can remain in service. Accurate evaluation of their reserve capacity is also important for decision-making regarding structural repairs. At the system level, finite element analyses of steel dual systems under column-removal scenarios showed that progressive-collapse response depends on the removed-column location and load redistribution through adjacent columns \cite{alimohammadi2020study}. Post-event assessment of steel structures still relies on on-site visual inspections \cite{ATC-20-1}, which can be time-consuming, subjective, and difficult to scale, particularly when large building portfolios require rapid evaluation \cite{deierlein1998summary, bonowitz2003northridge}. 

Structural health monitoring (SHM) research has increasingly adopted automated, data-driven assessment methods tailored to infrastructure. Although SHM primarily concerns continuous or long-term monitoring over an asset's service life, many sensing, representation, and learning techniques developed in this context are directly applicable to post-event damage assessment. Erkal and Hajjar \cite{erkal2017laser, guldur2020using} demonstrated that a graph-based method using geometric skeletons extracted from point clouds can effectively detect and classify surface damage such as cracks and concrete splinters. To facilitate automated structural assessment, several multi-class \cite{cha2018autonomous, Bianchi2021COCOBridge, Bianchi2021Corrosion} and multi-level \cite{gao2018deep} datasets have also been developed, providing valuable benchmarks for training and evaluating vision-based structural damage models. For steel structures, Pan and Yang \cite{pan20233d} proposed a 3D vision-based framework for quantifying out-of-plane displacements in thin-walled steel plates from point clouds.

Damage mechanisms such as nonlinear geometric instabilities in steel members produce localized deformations that are difficult to capture reliably in 2D imagery. Laser scanning and other 3D point-cloud technologies have been widely explored for SHM and geometric damage assessment, providing dense, non-contact measurements that can support decision-making \cite{olsen2010terrestrial, ZHANG2025106552}. Recent work has improved the robustness and precision of point-cloud generation for large, complex steel structures, which is a prerequisite for geometry-based assessment \cite{guo2021high}.  However, across image- and point-cloud-based structural assessment, most methods still emphasize damage detection and localization rather than estimating physically meaningful performance indicators, such as the remaining load-carrying capacity required for risk-informed assessment and decisions regarding structural repairs after natural hazards. In parallel, validated finite element datasets have recently been used to train machine learning models for predicting capacity and buckling-related resistance quantities of steel members~\cite{rabi2023prediction, rabi2024machine}.

Building on these advances in geometry-centric sensing, a distinct line of work has begun to link post-event deformation geometry directly to structural performance metrics. Gu et al. \cite{gu2025steel} introduced STEEL-3dPointClouds, a large database of steel columns capturing a wide spectrum of inelastic local-buckling geometries generated through high-fidelity simulations validated against experiments. The database provides detailed 3D point clouds of deformed members paired with ground-truth reserve capacities and additional response quantities such as stress and strain fields. It therefore provides a valuable foundation for learning relationships between inelastic local-buckling geometry and the remaining load-carrying capacity of steel members. As an initial demonstration, a k-nearest neighbors (kNN) model estimated reserve capacity reasonably well from deformed shapes \cite{gu2025steel}. Follow-up studies used residual and point-based neural networks to learn reserve capacity from prescribed coordinate-based representations of steel-column geometry \cite{Gu2025Compdyn, katircioglu2025quantifying}.

Although recent studies have shown that post-buckling geometry contains sufficient information to infer residual load-carrying capacity, few have learned an explicit mapping from 3D deformation shape to reserve capacity. These efforts have focused solely on steel columns \cite{katircioglu2025quantifying, Gu2025Compdyn}. No comparable methodology exists for hot-rolled wide-flange beams, although beams are likely to be damaged in capacity-designed steel MRFs. These representations do not explicitly encode the sampling topology of the member or the local curvature associated with buckling. In practice, post-buckling shapes may be captured by various non-contact sensing methods, each producing point clouds with different resolutions, sampling densities, and measurement imperfections. This variability is also a recognized challenge in point-cloud-based digital and simulation model reconstruction workflows \cite{fang2025scan}. Methods that are not robust to this variability can face major limitations in practical inspection scenarios. Finally, current reserve-capacity prediction models provide deterministic outputs without predictive uncertainty. Uncertainty quantification (UQ) is therefore essential for assessing the reliability of their predictions.

This study therefore addresses the need for a method that can estimate the reserve capacity of locally buckled steel beams directly from three-dimensional deformation data collected at different sampling densities.

In this study, we develop a deep learning-based framework for quantifying the reserve capacity of hot-rolled wide-flange beams in steel MRFs subjected to extreme loading. Building on the continuum finite element (CFE) simulation methodology used to generate STEEL-3dPointClouds \cite{gu2025steel}, we adapt the modeling framework to beams and construct a comprehensive dataset of beam reserve capacity under three distinct loading protocols: monotonic, symmetric cyclic, and collapse-consistent. The dataset captures a broad spectrum of local-buckling modes and corresponding reserve capacities. To extract structurally meaningful information from the resulting 3D point clouds, we encode each deformed beam as a graph whose edges follow the beam sampling topology and whose node features combine local curvature with positional encodings. Using this representation, we benchmark multiple graph neural network (GNN) architectures and demonstrate that the Graph Attention v2 (GATv2) model \cite{brody2022how} achieves superior predictive performance while remaining robust across different sampling densities of the beam geometry. This robustness is a key requirement for deployment with point-cloud data acquired under heterogeneous field conditions. In addition, we develop a comprehensive UQ framework that models aleatoric and epistemic sources of uncertainty and applies conformal calibration to produce statistically reliable prediction intervals. Together, these contributions establish a rigorous and practically deployable methodology for assessing the reserve capacity of steel beams based solely on their post-buckling deformation geometry.

The remainder of this paper is organized as follows. Section~\ref{sec:data} presents the CFE simulation methodology used to generate the steel beam dataset for training and testing the GNN models. Section~\ref{sec:methodology} describes the development and configuration of the GNN models and the UQ framework accounting for aleatoric and epistemic uncertainties. Finally, Section~\ref{sec:results} discusses the reserve-capacity prediction and UQ results, together with their physical interpretations and implications from an engineering perspective.

\section{Data Description} \label{sec:data}

\subsection{Overview} \label{sec:data_overview}
The focus is to predict the reserve capacity of hot-rolled wide-flange steel beams in capacity-designed steel MRFs under extreme loading (e.g., earthquakes). It is presumed that steel beams exhibit flexural yielding and inelastic local buckling that could compromise the member's ability to carry loads and may have to be repaired in the aftermath of earthquakes. For this purpose, a dataset is constructed from continuum finite element simulations (Section \ref{sec:numerical_simulation}), providing a realistic, yet fully controlled, environment for developing and benchmarking the proposed graph-based deep learning models. The steel beams are subjected to three distinct loading protocols that reflect characteristic loading histories encountered under severe operating conditions, such as earthquakes. The resulting CFE meshes are converted into point cloud representations capturing the local-buckling deformation patterns, from which the input graphs are subsequently constructed. The computation of the reserve capacity associated with each buckled geometry, used as ground-truth output for model training, is described in Section \ref{sec:reserve_capacity_calculation}, while the point cloud post-processing and feature extraction steps that define the model inputs are detailed in Section \ref{sec:data_processing}.

\subsection{Numerical modeling methodology} \label{sec:numerical_simulation}

The numerical modeling methodology relies on the approach previously developed for steel columns in \cite{gu2025steel}, with adaptations tailored to beam modeling. The key aspects are summarized below; full details are provided in \cite{gu2025steel}.

\begin{figure}
    \centering
    \includegraphics[width=0.7\linewidth]{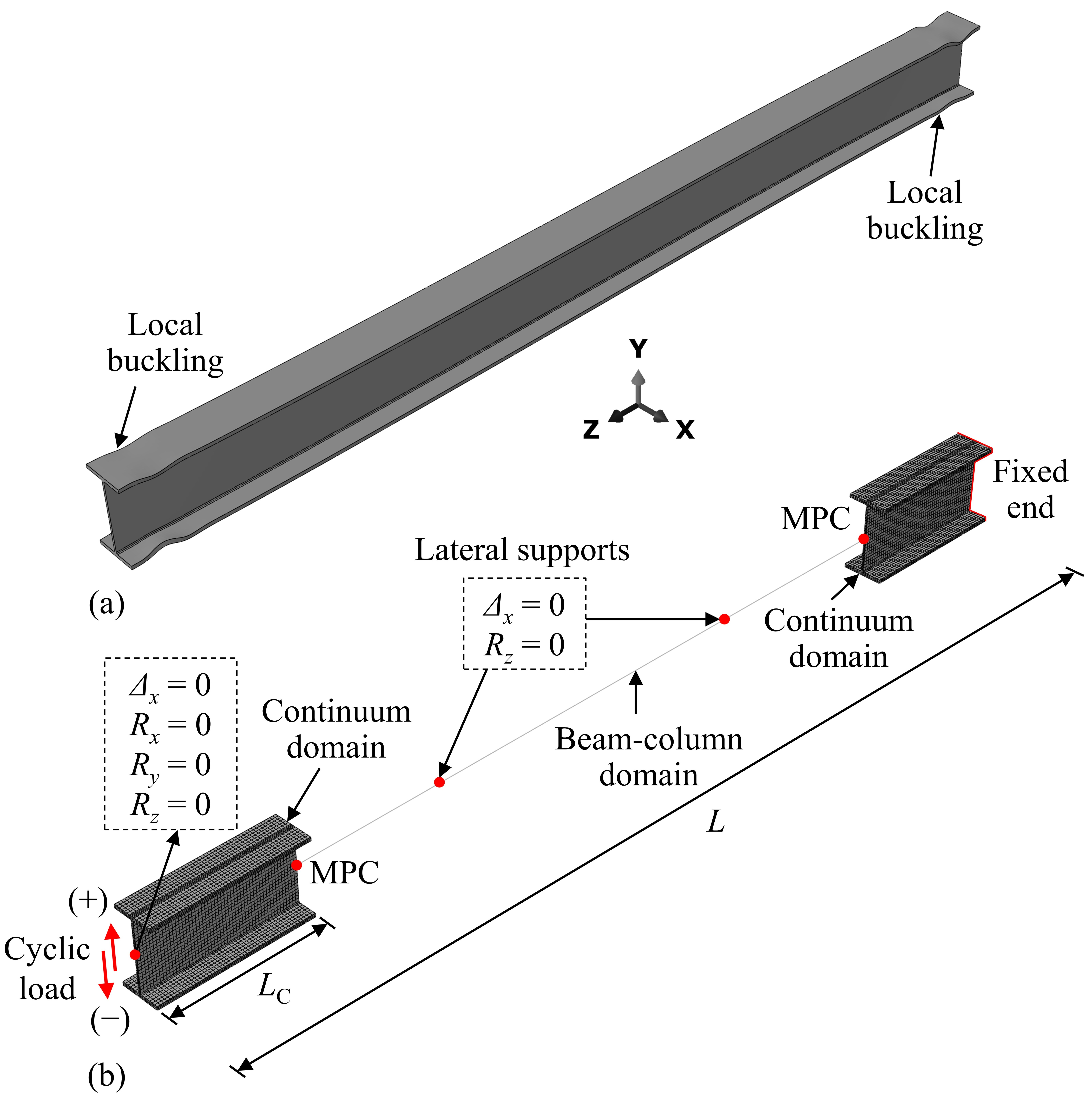}
    \caption{The multi-point constraint (MPC)-based numerical simulation methodology: (a) illustration of typical beam local buckling behavior; (b) illustration of MPC-based modeling approach.}
    \label{fig:mpc}
\end{figure}

All CFE models were developed and implemented in ABAQUS 2019 \cite{abaqus}. An implicit solver was deployed to conduct the analyses. The simulations employ the multi-point constraint (MPC) reduced-order modeling framework proposed by \cite{hartloper2022warping},  schematically illustrated in Figure \ref{fig:mpc}. In steel MRFs, inelastic local buckling is generally confined to the beam end regions where plastic hinges develop, whereas the remaining portions remain largely elastic, as illustrated in Figure \ref{fig:mpc}(a) unless lateral torsional buckling occurs in the absence of lateral bracing. Since these elastic regions contribute minimally to the local buckling and strength deterioration mechanisms of interest, discretizing them with detailed shell or solid elements results in unnecessary computational expense. To improve efficiency, the elastic regions may be modeled using beam-column elements and coupled to the detailed continuum domains through two warping-inclusive MPC constraints. This hybrid modeling strategy substantially reduces both computational time and memory demand while preserving the accuracy of the critical inelastic response. The buckled regions usually develop within 1.0$d$-1.5$d$ of the member ends \cite{elkady2018full, hartloper2022best}, therefore the continuum region length $L_{\rm C}$ is set to 2.0$d$,  to fully encompass the potential buckling deformation zone. This hybrid formulation reduces the analysis time and memory demands by over 70\% , while maintaining accuracy.

Idealized fixed-end boundary conditions are assumed at the member ends, following \cite{gu2025steel} and as illustrated in Figure \ref{fig:mpc}. This boundary condition represents typical beam end restraints in steel MRFs and may be used herein assuming that beam-to-column joints, i.e., panel zones remain elastic throughout the loading history, which is common in capacity-designed steel MRFs \cite{AISC341-22}. In particular, one member end is fully restrained in all six degrees of freedom, while the opposite end is constrained against rotations and out-of-plane translations. To prevent lateral-torsional buckling, equidistant lateral bracings are introduced along the member in accordance with design code provisions \cite{AISC341-22}, constraining the $x$-axis displacement and twist about the $z$-axis at selected sections, as shown in Figure \ref{fig:mpc}. The member is subjected to monotonic or cyclic transverse loading at the translational member end (i.e., global $y$-axis) as shown in Figure \ref{fig:mpc}. Additional modeling considerations, including the choice  of finite element types and mesh sizes, the adopted steel material constitutive formulation, local and global geometric imperfections, residual stresses, are discussed comprehensively in \cite{gu2025steel}. Hartloper et al. \cite{hartloper2022warping} has further validated the modeling approach with multiple structural steel members and subassemblies.

\begin{figure}
    \centering
    \includegraphics[width=0.8\linewidth]{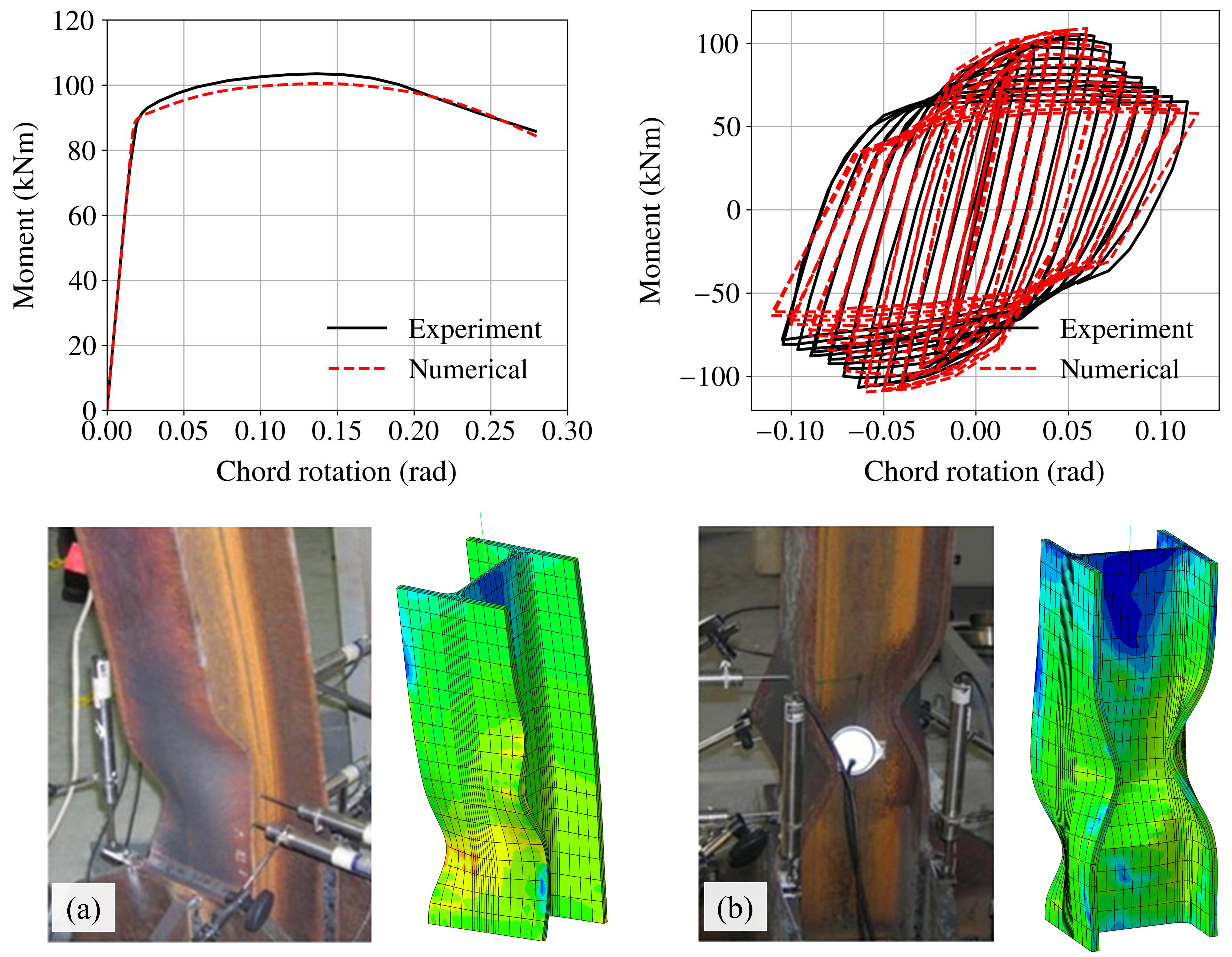}
    \caption{Validation of numerical modeling methodology against experimental results in literature \cite{d2012ultimate}: Comparison of experimental versus numerical results regarding moment -- rotation responses and buckling deformed shapes for the HEA 160 specimen (a) under monotonic loading, and (b) under symmetric cyclic loading.}
    \label{fig:validation}
\end{figure}

The numerical modeling methodology was validated against the experimental results reported \cite{d2012ultimate}. For this purpose, the monotonic and cyclic tests of a hot-rolled HEA160 beam were reproduced numerically. The tested specimen was characterized by a net length of 4000 mm, with the measured yield and ultimate strengths ranging from 328 to 346 MPa and from 456 to 475 MPa, respectively.  The simulated responses under monotonic and cyclic loading were compared with the corresponding experimental observations, as shown in Figure 3(a) and (b), respectively. Overall good agreement was achieved in terms of both the moment-rotation response and the local buckling deformation mode. Nevertheless, some discrepancies are observed, particularly in Figure \ref{fig:validation}(b), where the numerical model slightly underestimates the peak strength in each loading cycle after the onset of local buckling. This difference may be attributed to uncertainties in the representation of strain-hardening behavior. Since the experimental study did not report the complete material parameters required for its characterization, the corresponding constitutive parameters were adopted from our independently calibrated material model \citep{hartloper2021constitutive}, which may contribute to the observed differences. Despite these minor discrepancies, the overall agreement between the numerical and experimental responses remains satisfactory,  which indicates that the modeling approach can accurately capture the critical inelastic mechanisms, including strength deterioration and local buckling, while providing a computationally efficient representation of the beam response.

To capture a broad range of beam deformation patterns arising from inelastic local buckling near the beam ends under the prescribed loading protocols, the dataset spans a wide range of beam geometries and load cases. A total of 81 wide-flange (“W”) cross sections that are commonly used for steel beams in engineering practice in North America \cite{skiadopoulos2022seismic, elkady2014modeling} are included, ranging from W16 to W40. The corresponding local slenderness ratios span $24.0 \le h/t_{\rm w} \le 57.6$ and $4.2 \le b_{\rm f}/2t_{\rm f} \le 9.5$ where $h$, $b_{\rm f}$, $t_{\rm w}$, and $t_{\rm f}$ denote the fillet-to-fillet section depth, flange width, web and flange thickness, respectively (see Figure \ref{fig:intro}(a)). 

Three characteristic loading histories -- monotonic, the AISC symmetric cyclic \cite{AISC35822}, and collapse-consistent \cite{suzuki2020development} -- are  considered. In the symmetric cyclic protocol \cite{clark1997protocol}, loading amplitudes progressively increase and are applied symmetrically in both positive and negative directions. In contrast, the collapse-consistent protocol \cite{suzuki2020development} is asymmetric, consisting of a sequence of moderate inelastic cycles followed by large monotonic pushes at different drift levels, replicating the steel MRF response leading up to earthquake-induced collapse. These loading protocols encompass the dominant deformation demands associated with various extreme events; additional methodological details can be found in \cite{gu2025steel}.

The beam length, $L$, is fixed at 8 m across all configurations, resulting in a total of $81 \times 3 = 243$ simulations. As the steel beams are assumed to be laterally braced according to current standards \cite{AISC341-22}, the members are only prone to inelastic local buckling. Therefore, the member length is not expected to have an influence on the predominant failure mode as discussed in \cite{lignos2011deterioration}. The simulation results encompass the member behavior from the onset of flexural yielding, the peak and post-peak response due to the oset of local buckling and its progression throughout loading till the flexural strength of the member is reduced by $\sim$60\% relative to its peak flexural strength.

\subsection{Definition of reserve capacity and its computation} \label{sec:reserve_capacity_calculation}

After each numerical simulation, the deformed beam shapes and their corresponding reserve capacities throughout the loading history are recorded. The reserve capacity is defined as the ratio of the member's instantaneous flexural resistance to the peak flexural strength achieved during the entire loading process, providing a direct measure of strength deterioration. Therefore, its value lies in the interval $[0, 1]$. Because the beam can deform in two transverse directions, two reserve capacities are defined: $R_{\rm M}^{(+)}$ and $R_{\rm M}^{(-)}$, where the superscript sign indicates the direction of chord rotation applied at the beam end (see Figure \ref{fig:mpc}).

\begin{figure}
    \centering
    \includegraphics[width=0.7\linewidth]{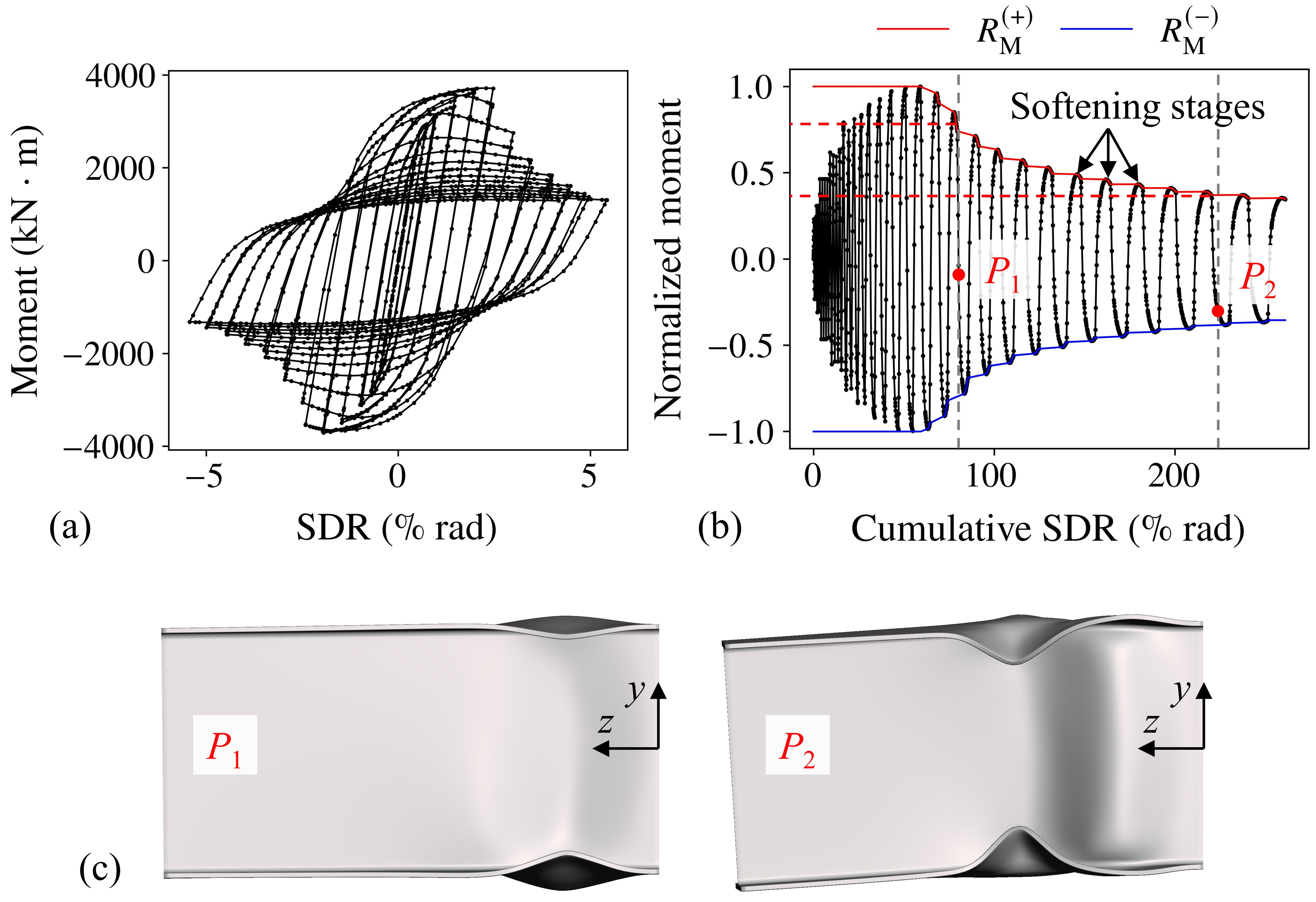}
    \caption{Calculation of reserve capacity: (a) beam end moment -- SDR curve attained during loading; (b) normalized moment -- cumulative SDR curve; (c) beam end local buckling deformed shapes.}
    \label{fig:reserve_capacity}
\end{figure}

A representative simulation is shown by the black curve in Figure \ref{fig:reserve_capacity}(a), which illustrates how the reserve capacity is computed. The figure shows the bending moment at the beam ends against the chord rotation $\theta$. Because the simulations use a Newton-Raphson solver, they proceed incrementally, and the intermediate converged solution points are shown as black dots in Figure \ref{fig:reserve_capacity}(a). Each  dot corresponds to a recorded deformed shape of the beam for which a reserve capacity value is assigned. The computation of reserve capacity is more easily visualized in the normalized moment -- cumulative $\theta$ space shown in Figure \ref{fig:reserve_capacity}(b). Here, the bending moment is normalized by its peak value,  and  the cumulative $\theta$ vector $\mathrm{\theta}^\mathrm{C} \in \mathbb{R}^{K}$ (with $K$ denoting the  number of load increments) is constructed  from the original $\theta$ sequence using Equation \ref{eq:CSDR}. This transformation provides a clearer representation of the member’s degradation trajectory and the corresponding reserve capacity evaluation.

\begin{equation}
    \mathrm{\theta}^{\mathrm{C}}_{m} =
    \begin{cases}
    0, & m = 1, \\
    \sum_{i=1}^{m-1} \left| \mathrm{\theta}^{\mathrm{C}}_{i+1} - \mathrm{\theta}^{\mathrm{C}}_{i} \right|, & 1 < m \le K.
    \end{cases}
    \label{eq:CSDR}
\end{equation}

Referring to Figure \ref{fig:reserve_capacity}(b), once the member reaches its peak flexural strength, the reserve capacity begins to decrease as inelastic local buckling develops. During the post-peak regime, either $R_{\rm M}^{(+)}$ or $R_{\rm M}^{(-)}$ is activated, depending on the loading direction associated with the local maximum in flexural resistance. Between successive softening points, intermediate reserve capacities are obtained by linear interpolation. The resulting degradation curves for both loading directions are shown in red and blue in Figure \ref{fig:reserve_capacity}(b). For visualization purposes, all $R_{\rm M}^{(-)}$ values are plotted on the interval $-1$ and $0$, although their true values lie within $[0,\,1]$.

After obtaining the reserve capacity curves, the reserve capacity associated with each deformed shape of the beam can be directly extracted. For instance, the buckled beam shapes illustrated in Figure \ref{fig:reserve_capacity}(c) correspond to the increment points $P_1$ and $P_2$ in Figure \ref{fig:reserve_capacity}(b), with associated $R_{\rm M}^{(+)}$ values of approximately 0.8 and 0.4, respectively. A more pronounced local buckling deformation corresponds to a lower reserve capacity of the steel beam, as expected. Although $R_{\rm M}^{(+)}$ and $R_{\rm M}^{(-)}$ appear nearly identical in Figure \ref{fig:reserve_capacity} due to the symmetric loading protocol, they may differ significantly under asymmetric loading histories. Further details of the definition and computation of reserve capacity in different loading protocols are provided in \cite{gu2025steel}. In total, 14,921 beam deformed shapes and their corresponding reserve capacities were obtained.

\section{Methodology} \label{sec:methodology}

\subsection{Problem Formulation} \label{sec:problem_formulation}
Graph neural networks provide a natural modeling framework for this problem, as they can represent irregular beam geometries, capture both local and global structural interactions, and remain invariant to node ordering and graph topology. Therefore, we formulate reserve capacity estimation as a supervised regression task on graphs constructed from the deformed beam geometries.  Each beam state is represented as a graph $\mathcal{G} = (\mathcal{V}, \mathcal{E})$ with $N=70$ nodes, where node features $\mathbf{f}_i \in \mathbb{R}^3$ encode local deformation characteristics (Section~\ref{sec:data_processing}). The number of nodes $N=70$ corresponds to intersections of seven beam's edges with ten equidistant cutting planes normal to the z-axis.  The model maps the input graph to the positive and negative reserve capacities,
\begin{equation}
    \{ \hat{R}_M^{(+)}, \hat{R}_M^{(-)}\} = \mathcal{F}(\mathcal{G}) \in \mathbb{R}^2,
\end{equation}
where $\mathcal{F}$ denotes the corresponding deep learning architecture. In particular, we compare six different GNN-based architectures described in Section~\ref{sec:gnn_methods}. Model performance is evaluated using the average of Mean Absolute Percentage Errors $\text{MAPE}^{(+)}$ and $\text{MAPE}^{(-)}$, corresponding to the predicted positive and negative reserve capacities:
\begin{equation}
\text{MAPE}^{(+)} = \frac{1}{S} \sum_{i=1}^S \left| \frac{R_{M, i}^{(+)} - \hat{R}_{M, i}^{(+)}}{R_{M, i}^{(+)}} \right|, \quad
\text{MAPE}^{(-)} = \frac{1}{S} \sum_{i=1}^S \left| \frac{R_{M, i}^{(-)} - \hat{R}_{M, i}^{(-)}}{R_{M, i}^{(-)}} \right|,
\end{equation}
where $S$ is the number of test samples, and $\hat{R}_{M}$ and $R_{M}$ denote predicted and reference reserve capacities, respectively. We report the mean of of the two errors as MAPE$_c$. For all experiments, we provide the mean and standard deviation of MAPE$_c$  over five runs with different random initializations.

\begin{figure}
    \centering
    \includegraphics[width=1.0\linewidth]{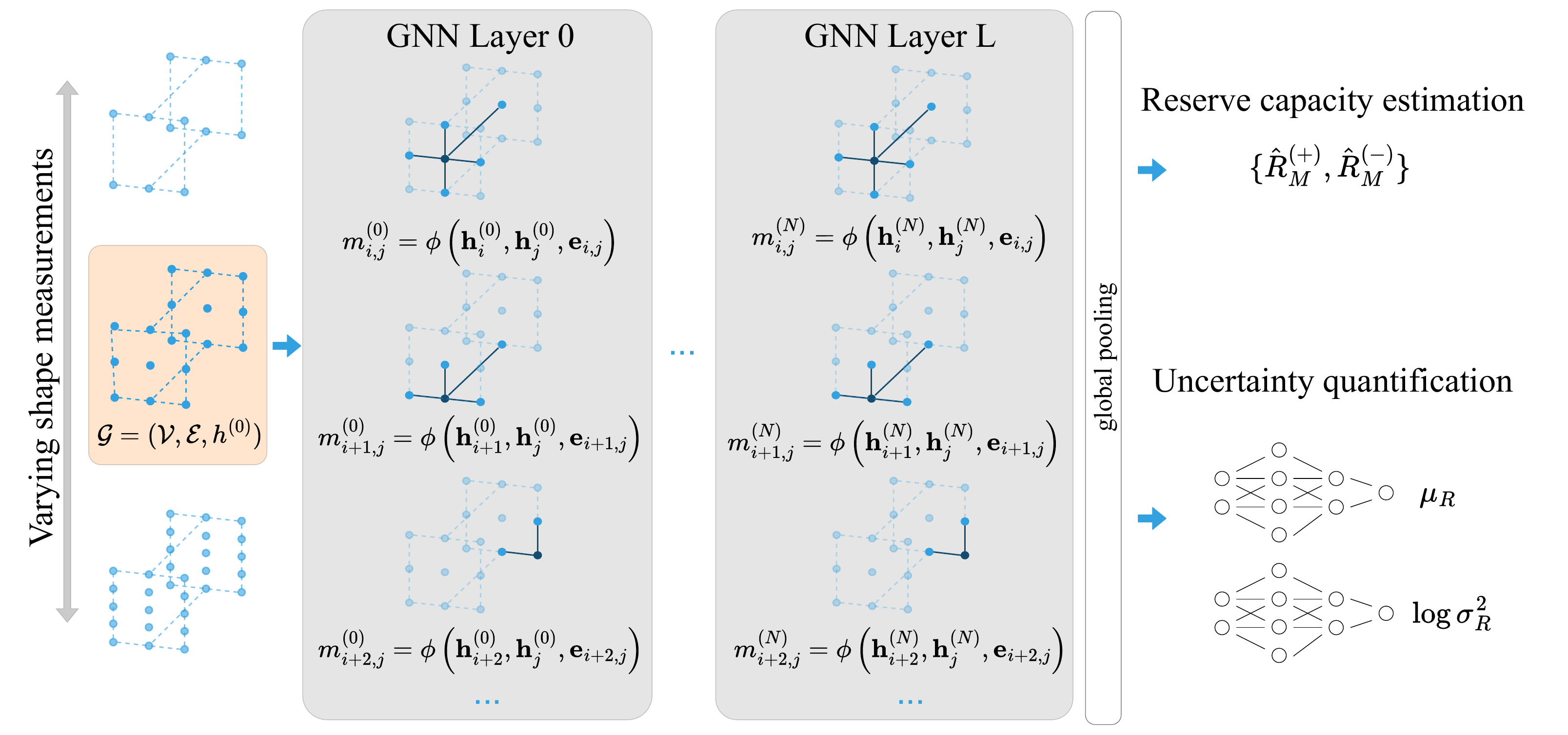}
    \caption{Reserve capacity prediction pipeline. The deformed beam is represented as a graph $\mathcal{G}=(\mathcal{V},\mathcal{E},\mathbf{h}^{(0)})$ and processed by GNN layers. After global pooling, a shallow fully-connected neural network predicts the positive and negative reserve capacities, $\hat{R}_M^{(+)}$ and $\hat{R}_M^{(-)}$.}
    \label{fig:model_scheme}
\end{figure}

\subsection{Graph Neural Networks} \label{sec:gnn_methods}

Graph Neural Networks (GNNs) extend deep learning to graph-structured data, allowing models to capture both local interactions and global dependencies in a principled way \cite{wu2020comprehensive}. A graph is generally denoted by $\mathcal{G} = \left( \mathcal{V}, \mathcal{E}, \mathbf{H} \right)$, where $\mathcal{V}$ is the set of nodes, $\mathcal{E}$ the set of edges, and $\mathbf{H} = \{\mathbf{h}_i\}_{i \in \mathcal{V}}$  the matrix of node features. Most modern GNN architectures follow the message-passing paradigm \cite{gilmer2017neural}. In each layer $l$, messages are first computed for every node $i$ from its neighbors $\mathcal{N}(i)$:
\[ m_{i}^{(l)} = \sum_{j \in \mathcal{N}(i)} \phi \left( \mathbf{h}_i^{(l)}, \mathbf{h}_j^{(l)}, \mathbf{e}_{i, j} \right) \]
where $e_{i,j}$ denotes optional edge features and $\phi$ is a learnable message function. The node embedding is then updated via an update function $\psi^{(l)}$:
\[ \mathbf{h}^{(l+1)} = \psi \left( \mathbf{h}^{(l)}_i, \mathbf{m}_i^{(l)} \right) \]
After several  message-passing layers, a global pooling operator, such as sum, mean, max, or attention-based pooling, is applied to aggregate all node embeddings extract into a fixed-size graph-level representation. A schematic overview of the GNN-based model is shown in Figure~\ref{fig:model_scheme}.

In our application, the developed method relies on point measurements of the deformed beam shape, producing a set of spatially distributed points that can be naturally represented as a graph with local connectivity. The graph connectivity follows the beam sampling topology. Each node is connected to adjacent nodes in the same sampled group along the $z$-direction and to nodes with the same $z$-index in neighboring sampled groups shown in Figure~\ref{fig:basement_nodes}. Once trained, GNNs can be applied to the graphs of varying structure because their architecture incorporates global pooling operations that yield fixed-size representations independent of the number of nodes. Furthermore, the message-passing mechanism, where each node aggregates information from its neighbors, enables GNNs to capture local patterns, such as local buckling, enhancing robustness of the model and generalization for the new beam's cross-sections.

In our work, we focus on several GNN-based algorithms and compare their performance on the reserve capacity prediction task. The first GNN model utilizes localized first-order approximation of the spectral graph convolutions, and is referred to as Graph Convolutional Network (GCN) \cite{kipf2017semi}. GCNs are computationally efficient and stable, making them well suited for large graphs. However, their reliance of simple averaging operations often leads to over-smoothing and limits performance for deeper architectures. Graph Convolutional Network II (GCNII) extension overcomes the over-smoothing problem of the previous method by utilizing initial residuals and identity mappings, which allows to build deeper GNNs \cite{chen2020simple}. This design improves expressive power and training stability for deep networks, at the cost of increased architectural complexity and additional hyperparameters. Next, we evaluate the Graph Isomorphism Network (GIN), which claims to extend the set of graph structures that can be identified by the previous GCNs, by representing the features of a node as a multiset and performing aggregation over this multiset \cite{xu2018powerful}. While GINs provide strong discriminative power for distinguishing graph structures, they can be sensitive to noise and typically require careful regularization. Another evaluated method incorporates dynamic graph attention mechanism and creates attention mask on the neighboring nodes based on the current node representation. The method is referred to as GATv2 \cite{brody2022how}.  GATv2 adaptively weights neigboring nodes, improving representational flexibility and interpretability, but implies higher computational cost and memory usage due to attention computations. The Principal Neighbourhood Aggregation (PNA) method employs multiple aggregation functions with degree-scalers, which replaces the traditional sum aggregators and allows the GNN to amplify signals depending on the degree of each node \cite{corso2020principal}. PNA is particularly effective for graphs with heterogeneous degree dsitributions, although its multi-aggregator design increases model size and training complexity. The last E(n) Equivariant Graph Neural Network (EGNN) method utilizes equivariant Euclidean transformations, bypassing the computational cost of spherical harmonics–based methods \cite{satorras2021n}. EGNNs preserve physical symmetries by construction, which is advantageous for modeling spatial deformations, but they typically require explicit geometric information and may offer limited benefits when positional features are noisy or incomplete.

The described methods employ global poolings, allowing processing of graphs with different structures. We provide the benchmarking results of the algorithms on the in- and -out-of-distribution graph samples and compare their performance to the classical Fully-Connected Neural Network (FNN) on the fixed sampling rate of the beam's shape. We demonstrate that the GNN-based algorithms, once trained on one sampling rate, can be applied to differently sampled graphs, which is not achievable with classic deep learning methods, such as FNN. Appendix\ref{app:gnn_comparison} provides the hyperparameters for each benchmarked model.

\subsection{Data Processing and Feature Extraction} \label{sec:data_processing}

\begin{figure}
    \centering
    \begin{subfigure}[b]{0.3\textwidth}
        \centering
        \includegraphics[width=\linewidth]{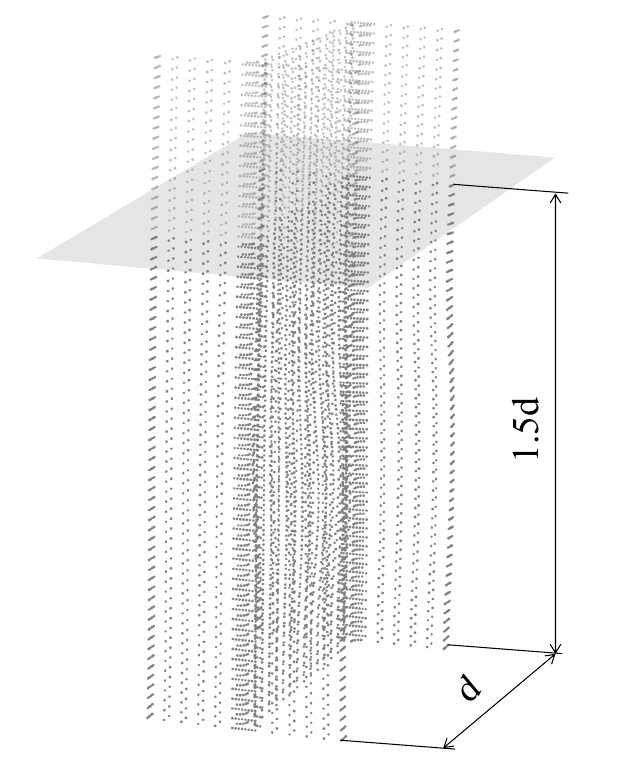}
        \caption{Point cloud crop}
        \label{fig:point_cloud_crop}
    \end{subfigure}
    \hspace{0.05\textwidth}
    \begin{subfigure}[b]{0.4\textwidth}
        \centering
        \includegraphics[width=\linewidth]{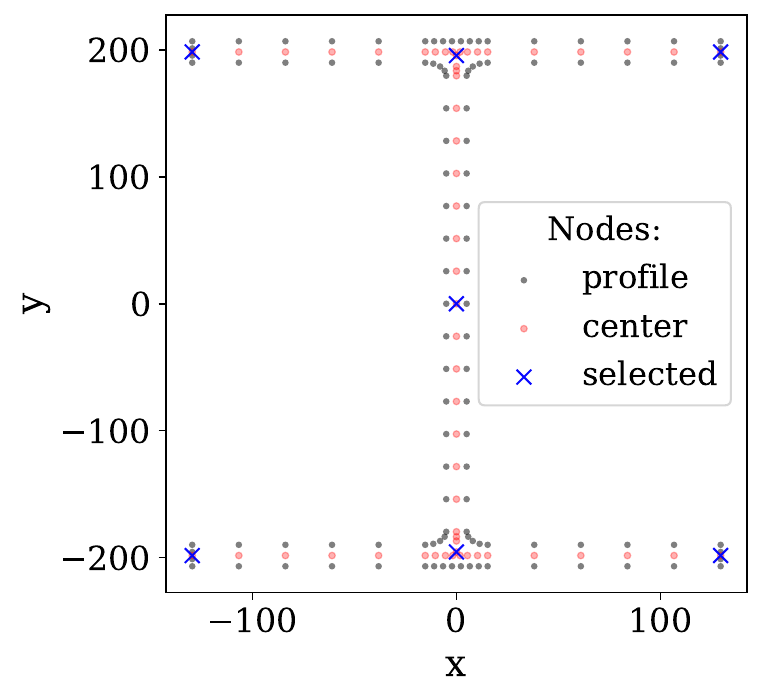}
        \caption{Cross-sectional node selection}
        \label{fig:basement_nodes}
    \end{subfigure}
    \caption{Preparation of the beam geometry for graph construction: (a) truncation of the point cloud at a distance of $1.5d$ from the fixed end; (b) cross-sectional locations of the seven selected groups of element centers.}
    \label{fig:geometry_preparation}
\end{figure}

\begin{figure}
    \centering
    \begin{subfigure}[b]{0.4\textwidth}
        \centering
        \includegraphics[width=\linewidth]{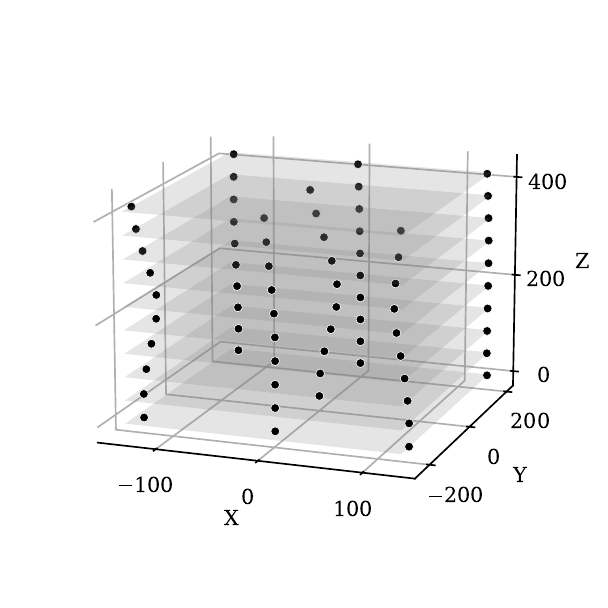}
        \caption{Center-node coordinates}
        \label{fig:center_nodes}
    \end{subfigure}
    \hspace{0.03\textwidth}
    \begin{subfigure}[b]{0.4\textwidth}
        \centering
        \includegraphics[width=\linewidth]{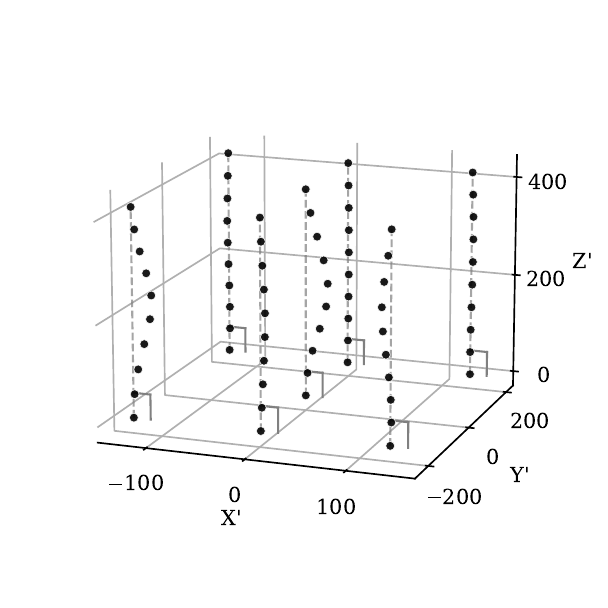}
        \caption{Deviation node features}
        \label{fig:deviation_node_features}
    \end{subfigure}

    \medskip
    \begin{subfigure}[b]{0.45\textwidth}
        \centering
        \includegraphics[width=\linewidth]{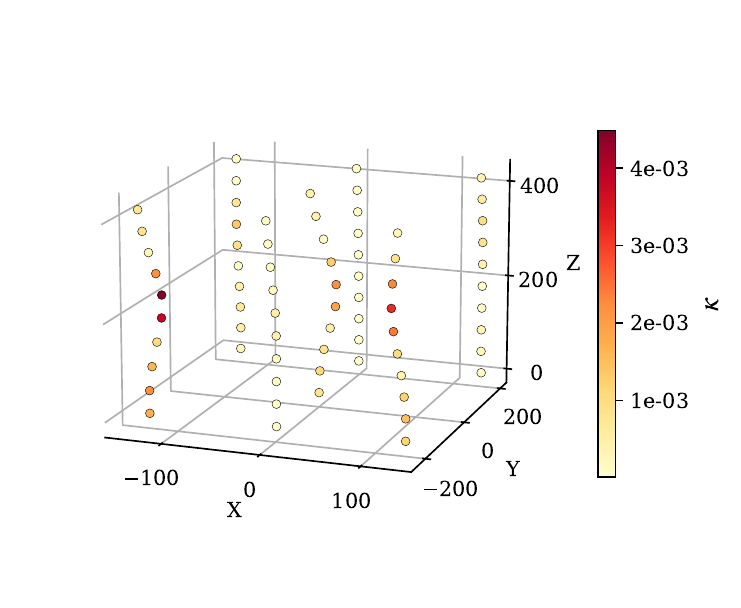}
        \caption{Curvature node features}
        \label{fig:curvature_features}
    \end{subfigure}
    \caption{Geometric representations of the sampled beam segment: (a) center-node coordinates; (b) node deviations from the straight line connecting the end nodes of each sampled group; (c) local curvature evaluated at the sampled nodes.}
    \label{fig:graph_representation}
\end{figure}

The deformed solid segment of each beam, represented by the finite element mesh, is subsequently used to construct the input features for the machine learning model. As a first step, the continuum region is truncated at a distance of 1.5$d$ from the fixed end, as illustrated in Figure~\ref{fig:point_cloud_crop}. The center coordinates of all continuum elements within this truncated region are collected to form a point cloud representation. From this point cloud, seven representative groups of element centers are extracted along the $z$-axis: four located at the flange edges, two at the web-flange junctions, and one along the midline of the web ( Figure~\ref{fig:basement_nodes}). This selection provides a structurally  meaningful sampling of the deformation while maintaining a compact graph representation. To ensure a consistent graph size across all samples, nodes are generated at the intersections of ten equidistant cutting planes within the interval $[ 0, 1.5d]$ and the seven predefined centerline groups. Intersection points are obtained by linearly interpolating between the centerline nodes within each group, as shown in Figure~\ref{fig:center_nodes}. The final graph thus contains $7 \times 10 = 70$ nodes, providing a compact yet structurally informative representation of the beam's deformation state throughout loading. To assess robustness with respect to spatial resolution, we additionally evaluate GNN performance for alternative sampling densities with 5 and 15 cutting planes resulting in the graphs with 35 and 105 nodes respectively.

Predicting the reserve capacity of steel beams solely from their deformed shape is inherently a data-demanding task. To improve the data efficiency of the deep learning models, we therefore investigate different feature-engineering strategies: raw coordinates of the centerline elements, deviation from the straight line connecting top and bottom nodes, and the local geometric curvature features. Our first approach applies the GNN-based model only to the coordinates of the previously extracted center nodes. However, although the reserve capacities evolve monotonically, the cyclic nature of the loading protocols can introduce unnecessary variation into the coordinates of the upper part of the continuum segment. To reduce this effect, we decrease the variance of point coordinates in the transverse directions of the beam. Specifically, for each of the seven sampled node groups, we  define a local group axis as the straight line connecting the top and bottom node of that group. For each local group axis, we then construct a new orthonormal basis $(X', Y',Z')$ by rotating the original coordinate system so that the line connecting the top and bottom nodes becomes collinear with the $Z'$-axis. In the transformed coordinates, the top node remains fixed in the transverse $(X', Y')$ plane throughout loading. The bottom nodes are subsequently aligned with their initial positions in the $(X,Y)$ plane, as illustrated in Figure~\ref{fig:deviation_node_features}. This transformation effectively removes the deformation mode that is strongly correlated with the imposed top displacement, i.e., rigid body movement, enabling the model to focus more on the deformation that is associated to the local buckling only. 

The third approach aims to isolate the information describing the amplitude of local buckling by generating an additional set of node features that encode the curvature of the beam edge at the center nodes. 
Similarly, each node group is represented as a sequence of points in three-dimensional space. We quantify the local curvature along the edge by first computing first- and second-order numerical derivatives using finite differences. The local geometric curvature $\kappa$ is then obtained using the Frenet-Serret curvature formula:

\begin{equation}
    \kappa = \frac{||\mathbf{d}' \times \mathbf{d_2}''||}{||\mathbf{d}'||^3 + \epsilon},
\end{equation}

where $\mathbf{d}'$ denotes the first derivative, $\mathbf{d}'$ is the second derivative, and $\epsilon = 10^{-6}$ is a constant added for numerical stability. This procedure yields a curvature value at each node of the input graph. In addition to decorrelating the coordinates from the imposed displacement at the free end, the curvature features aim to quantify severity of the local buckling. The resulting curvature distribution of curvature features is shown in Figure \ref{fig:curvature_features}.

Curvature relies on second-order numerical derivatives and may therefore be sensitive to FE mesh refinement. The deformed FE geometry is interpolated onto fixed, uniformly spaced graph nodes before differentiation. The FE mesh consequently affects curvature only through the resolved buckling geometry, while the evaluation locations and finite-difference spacing remain unchanged. The adopted continuum discretization follows established mesh-sensitivity recommendations \cite{gu2025steel} and is validated against experimental observations of local post-buckling deformation (Section~\ref{sec:numerical_simulation}).

\subsection{Selection of Test Beams} \label{sec:splits}

To evaluate the performance of GNN-based models across beams with different cross-sections, we design a train-test splitting strategies based on local slenderness ratios $d/t_w$, $b_f/2\,t_f$ and $d/b_f$, where $d$ is the depth of section, $t_w$ is the web thickness, $b_f$ -- the flange width, and $t_f$ is the flange thickness. The principal train-test splitting strategy samples the training cross-sections within the train distribution. Additionally, we prepare the out-of-distribution split to evaluate generalization capabilities of the GNN-based models.

\begin{figure}
    \centering
    \begin{subfigure}{0.49\textwidth}
        \includegraphics[width=\textwidth]{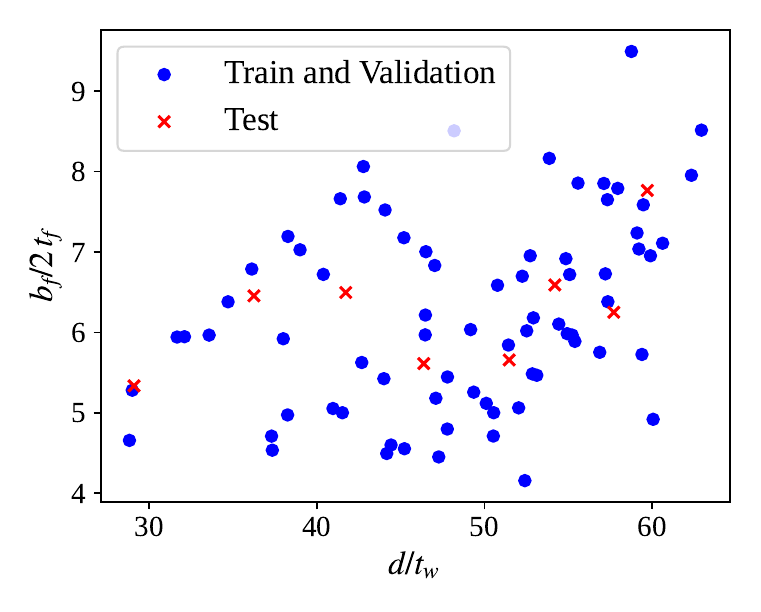}
        \caption{}
        \label{fig:id-split}
    \end{subfigure}
    \begin{subfigure}{0.49\textwidth}
        \includegraphics[width=\textwidth]{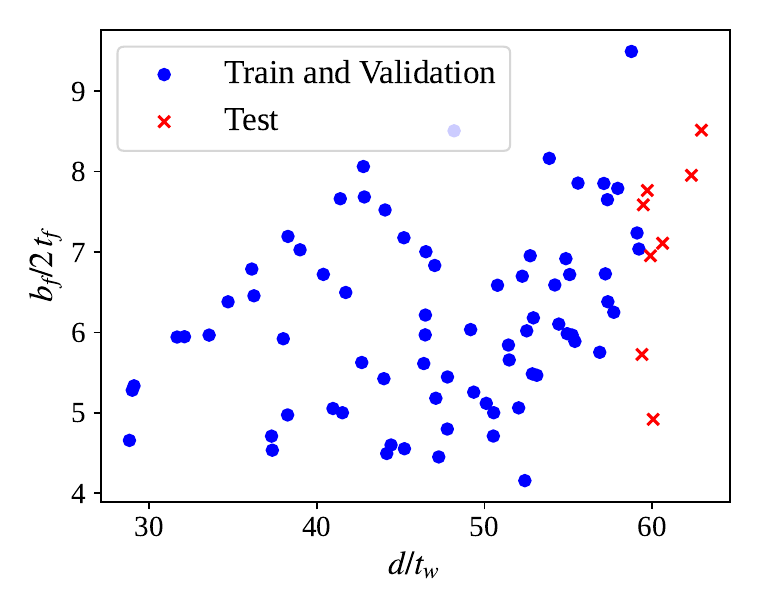}
        \caption{}
        \label{fig:ood-split}
    \end{subfigure}
    \caption{Splitting strategies of the dataset: (a) in-distribution, (b) out-of-distribution.}
    \label{fig:split_strategies}
\end{figure}

The in-distribution (ID) split samples test cross-sections within the distribution of the train cross-sections. To choose the test-samples all cross-sections are grouped into eight clusters using the $k$-means algorithm in the space of local slenderness ratios. For each determined cluster we choose one cross-section closest to its centroid, as depicted in Figure \ref{fig:id-split}. In total, we obtain eight cross-sections for testing the algorithms and 71 cross-sections for training and validation of the models.

The out-of-distribution (OOD) split is designed to evaluate extrapolation capabilities. For this we choose eight beams with the largest $d/t_w$ values as the test set. The chosen beams fall outside the range of the training distribution, making this split a test of extrapolation performance for the GNN-based models. In all experiments, we evaluate the models' performance on the ID splitting strategy, while the extrapolation capabilities are tested within the OOD splitting strategy in Section \ref{sec:ml_methods_comparison}.

\subsection{Uncertainty Quantification} \label{sec:uncertainty_quantification}

For reliable deployment of the developed method in a structural engineering context, it is essential to estimate the uncertainty of the predicted reserve capacity of steel beams. The methods of estimating a confidence of statistical algorithms are usually referred to as UQ methods. In machine learning context, UQ distinguishes mostly between two types of uncertainty: aleatoric and epistemic \cite{hullermeier2021aleatoric}. Aleatoric uncertainty originates from the variability of experiments due to the random effects. This type of uncertainty can not be reduced by additional information about the experiment. In contrast, epistemic uncertainty, originating from the imperfections of the statistical model, can be reduced by the additional sources of information.

To estimate the aleatoric uncertainty, we extend our GNN-based model with two FNN-heads (Figure~\ref{fig:model_scheme}. The modified model returns a Gaussian distribution of the reserve capacity with the mean and variance, $\hat{R} \sim \mathcal{N}(\boldsymbol{\mu}_{\theta}(x), \text{diag} \boldsymbol{\sigma}^2_{\theta}(x)),$ where $\boldsymbol{\mu}_{\theta}(x) \in \mathbb{R}^2$ denotes the predictive mean and $\boldsymbol{\sigma}^2_{\theta}(x) \in \mathbb{R}^2$ the predictive variance. The first FNN-head aims at predicting the mean $\mu^{(+)}$ and $\mu_{(-)}$, while the second one returns the log-variance $\log \boldsymbol{\sigma}^2$, as depicted in Figure \ref{fig:model_scheme}. We define the aleatoric uncertainty as $\sigma^2_{\text{ale}}(x) = \frac{1}{K} \sum^K_{k=1} \sigma^2_k (x)$. The extended model training is carried out by minimizing the Gaussian negative log-likelihood,
\begin{equation}
    \mathcal{L}_{NLL} (\theta) = \frac{1}{N} \sum_{i=1}^N \frac{1}{2} \sum_{d \in \{ +, - \}} \left[ \frac{\left(R_{M,i}^{(d)} - \mu_i^{(d)}(\theta)\right)^2}{\sigma_i^{2, (d)}(\theta)} + \ln \sigma_i^{2,(d)}(\theta) \right]
\end{equation}

where $\boldsymbol{R}_M$ denotes the reference values of the reserve capacities. The loss $\mathcal{L}_{NLL}$ explicitly penalized deviations of the predicted mean from the reference values as well as systematic underestimation of variance.

Epistemic uncertainty is quantified through an ensemble approach based on bootstrap aggregation and random initialization of the model's weights. An ensemble of $K=5$ models $\{ \mathcal{M}_k \}^K_{k=1}$ is trained, each on the bootstrap-resampled training data, while out-of-bag samples are used for validation. The models $\mathcal{M}_k$ have the original GNN-architecture without adding FNN-heads, and return only the mean value of the predicted reserve capacity $\mu_k$. The aggregated ensemble prediction is obtained by averaging the means,
\begin{equation}
    \bar{\mu} (x) = \frac{1}{K} \sum^K_{k=1} \mu_k (x).
\end{equation}
We obtain the epistemic uncertainty $\sigma^2_{epi}$ as a variance of the predicted mean over the ensemble predicted means:
\begin{equation}
    \sigma^2_{\text{epi}} = \frac{1}{K-1} \sum^K_{K-1} \left( \mu_k(x) - \bar{\mu}(x) \right)^2,
\end{equation}
with the total predictive variance obtained as
\begin{equation}
    \sigma^2_{\text{pred}} (x) = \sigma^2_{\text{epi}}(x) + \sigma^2_{\text{ale}}(x).
\end{equation}

Although the ensemble-based approach provides informative uncertainty estimates, it does not guarantee that the predicted confidence intervals are statistically reliable, especially when the available data is limited. In particular, ensembles capture model variability by training multiple predictors on resampled data, but they do not provide a formal coverage guarantee. When the training set is limited or contains distributional shifts, the ensemble's variance may under- or overestimate the true predictive uncertainty, leading to incorrect intervals. To address this limitation, we apply split-conformal calibration on a held-out calibration set \cite{vovk2020conformal}. For each calibration example $(x_i, y_i)$, we compute nonconformity scores based on standardized residuals,
\begin{equation}
    r_i = \max_{d \in \{ +, - \}} \frac{\left| R_{M, i}^{(d)} - \bar{\mu}^{(d)} (x_i) \right|}{\sqrt{\sigma^{2,(d)}_{\text{pred}} (x_i)}},
\end{equation}
and select the empirical quantile $q_{\alpha}$ corresponding to the desired nominal coverage $1 - \alpha$. The final calibrated intervals are then given by
\begin{equation}
    \left[ \bar{\mu} (x) - q_{\alpha} \cdot \sqrt{\sigma^2_{\text{pred}}}, \bar{\mu} (x) + q_{\alpha} \cdot \sqrt{\sigma^2_{\text{pred}} (x)} \right].
\end{equation}
The calibration ensures valid coverage for independent and identically distributed calibration and test sets, which is not strictly guaranteed in practice but is encouraged in our setting of the train-test split strategy described in Section \ref{sec:splits}.

To assess the quality of the predicted uncertainty, we report two metrics. The Prediction Interval Coverage Probability (PICP) is defined as the fraction of test samples for which the ground-truth reserve capacity falls inside the predicted confidence interval. For a well-calibrated mode, PICP should match the target nominal level, e.g. 90\%. The Mean Prediction Interval Width (MPIW) measures the average width of the predicted confidence interval and reflects the sharpness of the uncertainty estimates. For two models with comparable PICP, a smaller MPIW indicates more informative, less conservative intervals. Both metrics are computed separately for positive and negative reserve capacities.

\section{Results} \label{sec:results}

The Results section first compares the shape representations and machine-learning methods and then examines predictive uncertainty, loading protocol, and cross-sectional slenderness.

\subsection{Shape Processing Strategies} \label{sec:shape_processing_strategies}

To assess the influence of the input shape representation on predictive performance, we evaluate a baseline FNN trained on three different node feature types extracted from the finite element meshes of the beams: raw coordinates of the center nodes, deviations from the linear mode of the beam's free end displacement, and local curvature of the beam edges. These representations were introduced in Section~\ref{sec:splits} and aim to de-correlate the values of the node features and displacement of the beam's free end by capturing local buckling-sensitive descriptors.

The FNN baseline consists of three fully connected layers, each comprising 1000 neurons with ReLU activations. The network outputs two scalar quantities corresponding to the predicted positive and negative reserve capacities, $\hat{R}_M^{(+)}$ and $\hat{R}_M^{(-)}$, respectively. The model is trained to minimize the mean squared error (MSE) loss, and evaluated using the composite mean absolute percentage error metric $\text{MAPE}_c$ averaged over both directions of loading (i.e., positive/negative reserve capacity).  The architecture of the model and the training setup are reported in Appendix~\ref{app:shape_processing_fnn}. We report the mean and standard deviation values over five independent runs with random weight initialization. We examine $\text{MAPE}_c$ on in- and out-of-distribution of the test beams to evaluate generalization capabilities inherent to the corresponding shape representation.

\begin{table}
    \centering
    \caption{Performance of FNN-model on three different node feature types: coordinates of the center nodes, deviation from the linear mode of displacement, curvature of the edges.}
    \begin{tabular}{l|c|c}
        \toprule
        \textbf{Node features} & ID \textbf{MAPE}$_c$, \% & OOD \textbf{MAPE}$_c$, \% \\
        \midrule
        Coordinate & $0.83 \pm 0.06$ & $1.02 \pm 0.07$\\
        Deviation & $0.78 \pm 0.13$ & $0.98 \pm 0.11$ \\
        \textbf{Curvature} & $\mathbf{0.61 \pm 0.03}$ & $\mathbf{0.68 \pm 0.04}$ \\
        \bottomrule
    \end{tabular}
    \label{tab:features_comparison}
\end{table}

As shown in Table~\ref{tab:features_comparison}, the curvature-based representation yields the lowest $\text{MAPE}_c$ across both in- and out-of-distribution evaluations, improving the prediction accuracy by more than 25\% compared to raw coordinate inputs. This result indicates that the curvature node features provide the most informative representation for the reserve capacity regression task. Unlike node coordinates, curvature encodes local geometric nonlinearity associated with inelastic local buckling, while being less sensitive to displacements of the beam's free end. The deviation-based node features, although partially compensating the beam's free-end displacement, remain less discriminative for quantifying reserve capacity. Therefore, in the subsequent experiments, the curvature is employed as the primary node feature representation, while the center node coordinates are retained as positional encodings to preserve spatial distribution of the nodes.

\subsection{Performance of Different Machine Learning Methods} \label{sec:ml_methods_comparison}

In this experiment, we compare a set of GNN-based architectures on the reserve capacity prediction task. GNN-based methods are described in Section ~\ref{sec:gnn_methods} and include GCN, GCNII, GIN, GATv2, PNA and EGNN. Additionally, we compare the performance against a feed-forward neural network baseline (FNN). Models are trained on graphs constructed with 10 equidistant cutting planes along the $z$-axis within the truncated beam segment $[0, 1.5d]$ (Section~\ref{sec:data_processing}), and evaluated under three sampling regimes: 5 (coarser), 10 (training resolution), and 15 (finer) section cuts. The experimental setup and the main hyperparameters of the methods are reported in Appendix~\ref{app:gnn_comparison}. Table~\ref{tab:benchmarks} reports $\text{MAPE}_c$ (mean $\pm$ std over 5 runs) for both in-distribution (ID) and out-of-distribution (OOD) splits (Section~\ref{sec:splits}). The corresponding $R^2$ values are provided in Appendix~\ref{app:r2_benchmarks}.

\begin{table}
    \centering
    \caption{Benchmarking of the algorithms on the reserve capacity prediction task for different sampling rate of the beam's shape graph. The mean and standard deviation are calculated across 5 runs.}
    \begin{tabular}{c|c|c|c}
        \toprule
        \multirow{2}{*}{Model} & \multicolumn{3}{c}{MAPE$_c$, \%} \\
        \cmidrule(lr){2-4}
         & 5 section cuts (testing) & 10 section cuts (training) & 15 section cuts (testing) \\
        \midrule
        \multicolumn{4}{c}{\textbf{In-distribution test beams selection}} \\
        \midrule
        FNN & N/A & \textbf{0.52 ± 0.03} & N/A \\
        \midrule
        GCN & 1.21 ± 0.01 & 0.69 ± 0.04 & 0.78 ± 0.16 \\
        GCNII & 1.26 ± 0.12 & 0.67 ± 0.07 & 0.78 ± 0.07 \\
        GIN & 1.16 ± 0.16 & 0.65 ± 0.05 & 0.65 ± 0.03 \\
        GATv2 & 1.28 ± 0.09 & \textbf{0.59 ± 0.03} & \textbf{0.64 ± 0.08} \\
        PNA & \textbf{1.03 ± 0.10} & 0.68 ± 0.06 & 0.67 ± 0.02 \\
        EGNN & 1.60 ± 0.38 & 0.70 ± 0.03 & 0.92 ± 0.11 \\
        \midrule
        \multicolumn{4}{c}{\textbf{Out-of-distribution test beams selection}} \\
        \midrule
        FNN & N/A & 0.82 ± 0.05 & N/A \\
        \midrule
        GCN & \textbf{1.23 ± 0.12} & 0.69 ± 0.06 & 0.80 ± 0.06 \\
        GCNII & 1.49 ± 0.21 & 0.67 ± 0.04 & 1.00 ± 0.14 \\
        GIN & 1.29 ± 0.08 & 0.66 ± 0.05 & \textbf{0.75 ± 0.04} \\
        GATv2 & 1.78 ± 0.45 & \textbf{0.63 ± 0.04} & 0.83 ± 0.06 \\
        PNA & 1.29 ± 0.11 & 0.69 ± 0.05 & 0.83 ± 0.12 \\
        EGNN & 1.44 ± 0.26 & 0.69 ± 0.05 & 0.68 ± 0.03 \\
        \bottomrule
    \end{tabular}
    \label{tab:benchmarks}
\end{table}

Across ID and OOD settings, GATv2 attains the lowest error at the training resolution (10 cuts), while GIN and GATv2 demonstrate lowest error on the 15-cut evaluation. Performance consistently degrades for the 5-cut setting, indicating that coarser sampling decreases the fidelity of local-buckling descriptors that determine the reserve capacity capacity prediction. Moving from 10 to 15 cuts is generally neutral to mildly beneficial, suggesting diminishing returns once local features are sufficiently resolved. Interestingly, the FNN baseline achieves a strong performance at the training resolution. This can be attributed to the use of curvature-based features, which are already highly informative of local buckling and deformation patterns, reducing the need for explicit spatial aggregation.

A key practical advantage of GNNs over FNNs, as well as the classic deep learning methods, is their ability to operate on variable graph structures without retraining \cite{wu2020comprehensive}. Through permutation-invariant global pooling and local message passing, a trained GNN can consume beam graphs sampled at different densities (5/10/15 cuts) and with minor topological variations that naturally arise in field measurements. In contrast, the FNN baseline is tied to a fixed input dimensionality and cannot be deployed when the sampling grid changes, which is a frequent constraint in real inspections (e.g., sensor dropouts, access limitations, or adaptive scanning). Empirically, this structural flexibility manifests in Table~\ref{tab:benchmarks}: while the FNN achieves a strong $\text{MAPE}_c$ at the training resolution, it is inapplicable at 5 and 15 cuts, whereas GNNs retain competitive accuracy across all three regimes. This sampling-robust generalization is central for real-world reuse workflows where identical discretizations cannot be guaranteed.

In summary, these results motivate GNNs as the default choice for assessment of steel beams that may exhibit inelastic local buckling under monotonic or cyclic loading, as they deliver high accuracy at the training resolution, generalize across sampling densities that reflect realistic data-collection variability, and leverage relational structure to capture local-buckling patterns. In the subsequent experiments we employ GATv2 as the best overall performing approach. Moreover, we perform the search of the optimal hyperparameters for GATv2 described in Appendix~\ref{app:hyperparameters_search}.

\subsection{Uncertainty Quantification} \label{sec:uncertainty_quantification_results}

\begin{figure}
    \centering
    \begin{subfigure}[b]{0.49\textwidth}
        \centering
        \includegraphics[width=\textwidth]{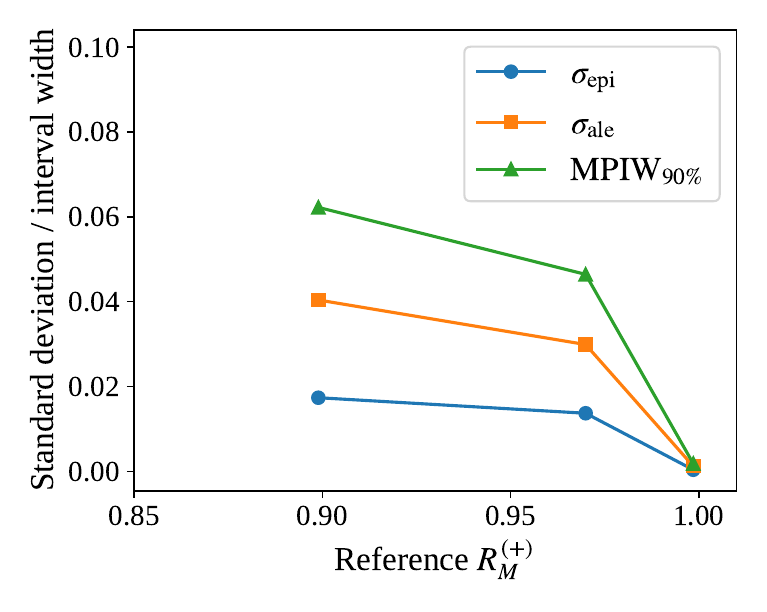}
        \caption{$R_M^{(+)}$}
    \end{subfigure}
    \begin{subfigure}[b]{0.49\textwidth}
        \centering
        \includegraphics[width=\textwidth]{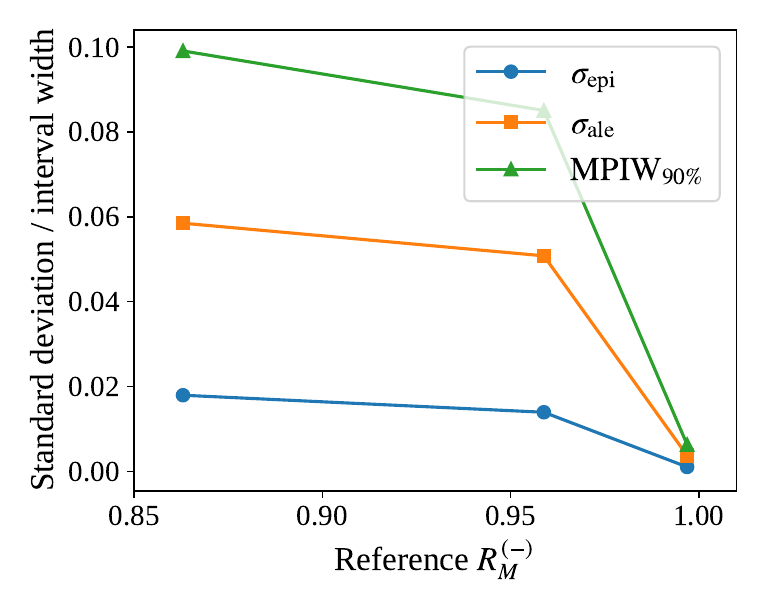}
        \caption{$R_M^{(-)}$}
    \end{subfigure}
    \caption{Evolution of epistemic uncertainty $\sigma_{\mathrm{epi}}$, aleatoric uncertainty $\sigma_{\mathrm{ale}}$, and the calibrated interval width $\mathrm{MPIW}_{90}$ as functions of the reference reserve capacities $R_M^{(+)}$ and $R_M^{(-)}$.}
    \label{fig:uncertainty_vs_reserve_capacity}
\end{figure}

We evaluate the predictive uncertainty, focusing on the decomposition into aleatoric, epistemic, and total components. Figure ~\ref{fig:uncertainty_vs_reserve_capacity} shows the evolution of these uncertainty components, as well as the mean prediction interval width (MPIW) at 90\% nominal coverage for both negative and positive reserve capacities. The uncertainty is low for higher reserve capacities and increases as the reserve capacity decreases, indicating that predictions become less certain as the beam's buckling progresses. The aleatoric component is notably larger than the epistemic uncertainty, suggesting that the variability intrinsic to the data and geometric deformation patterns is the most dominant source of uncertainty. The overall MPIW follows the combined trend of both components and provides a direct measure of the total predictive interval at the 90\% confidence level.

\begin{figure}
    \centering
    \begin{subfigure}[b]{0.49\textwidth}
        \centering
        \includegraphics[width=\textwidth]{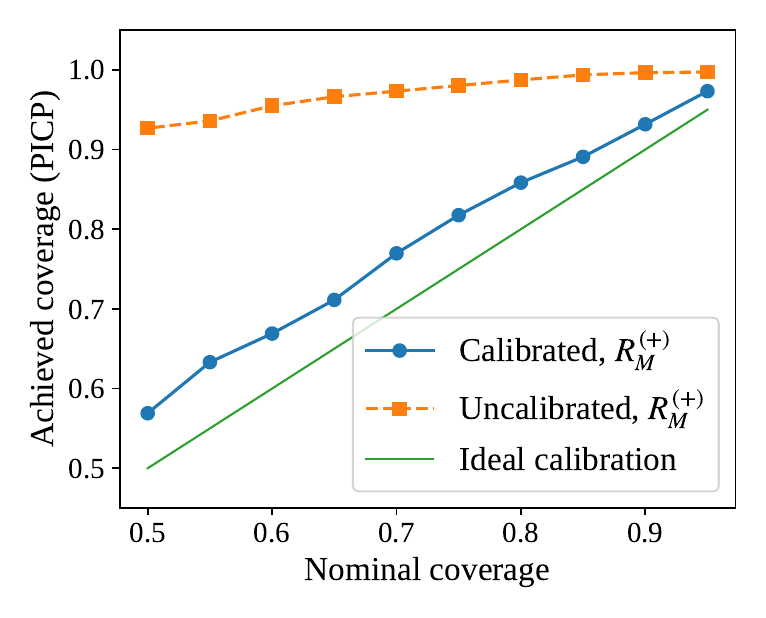}
        \caption{Calibration for $\hat{R}_M^{(+)}$}
    \end{subfigure}
    \begin{subfigure}[b]{0.49\textwidth}
        \centering
        \includegraphics[width=\textwidth]{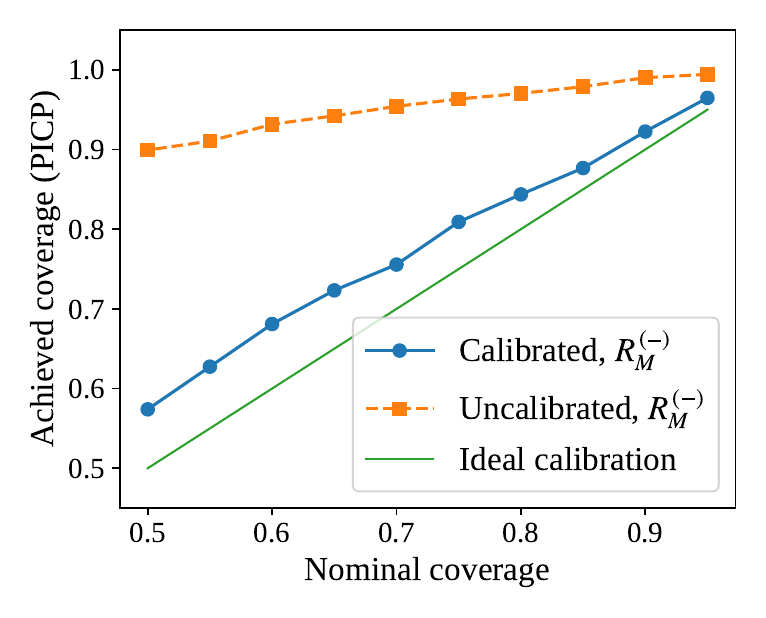}
        \caption{Calibration for $\hat{R}_M^{(-)}$}
    \end{subfigure}
    \caption{Calibration curves showing achieved coverage (PICP) versus nominal coverage for the predicted reserve capacity components $\hat{R}_M^{(+)}$ and $\hat{R}_M^{(-)}$.}
    \label{fig:calibration_curves}
\end{figure}

The calibration quality of the predictive intervals is assessed in Figure ~\ref{fig:calibration_curves}, which shows the achieved coverage (PICP) versus the nominal coverage. The conformal calibration aligns with the ideal calibration, demonstrating effective correction of the residual miscalculation and achieves near-nominal empirical coverage on the test set for both positive and negative reserve capacities.

\begin{figure}
    \centering
    \begin{subfigure}[b]{0.49\textwidth}
        \centering
        \includegraphics[width=\textwidth]{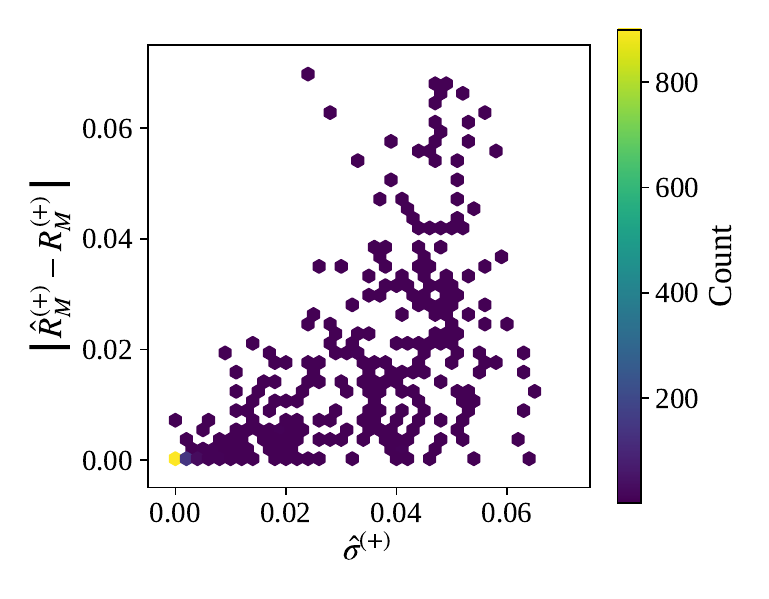}
        \caption{$R_M^{(+)}$}
    \end{subfigure}
    \begin{subfigure}[b]{0.49\textwidth}
        \centering
        \includegraphics[width=\textwidth]{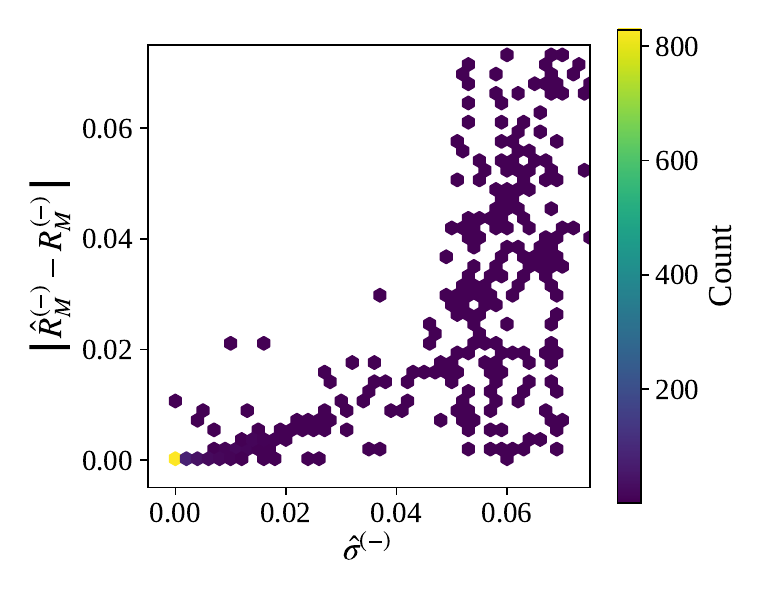}
        \caption{$R_M^{(+)}$}
    \end{subfigure}
    \caption{Prediction error versus test set standard deviation $\sigma$}
    \label{fig:error_vs_sigma}
\end{figure}

Finally, Figure ~\ref{fig:error_vs_sigma} presents the relationship between the absolute prediction error $|R_M^{(d)} - \hat{\mu}^{(d)}|$ and the predicted standard deviation $\sigma$. For both reserve capacities of steel beams, the prediction error increases monotonically with $\sigma$, confirming that the predicted uncertainty is informative, i.e. larger $\sigma$ values correspond to less accurate predictions. This indicates that the model's uncertainty estimates meaningfully reflect the predictive reliability.

\subsection{Influence of the Loading Protocol and Local Slenderness Ratios}

A practical requirement for geometry-based reserve capacity estimation is that predictions remain stable across different loading protocols and cross-sectional slenderness regimes. These are known to strongly influence the post-buckling behavior of structural members \cite{suzuki2021experimental}. Therefore, we explicitly examine whether these factors introduce systematic biases in the learned mapping between the deformation geometry of steel beams and their reserve capacity.

\begin{figure}
    \centering
    \begin{subfigure}[b]{0.4\textwidth}
        \centering
        \includegraphics[width=\textwidth]{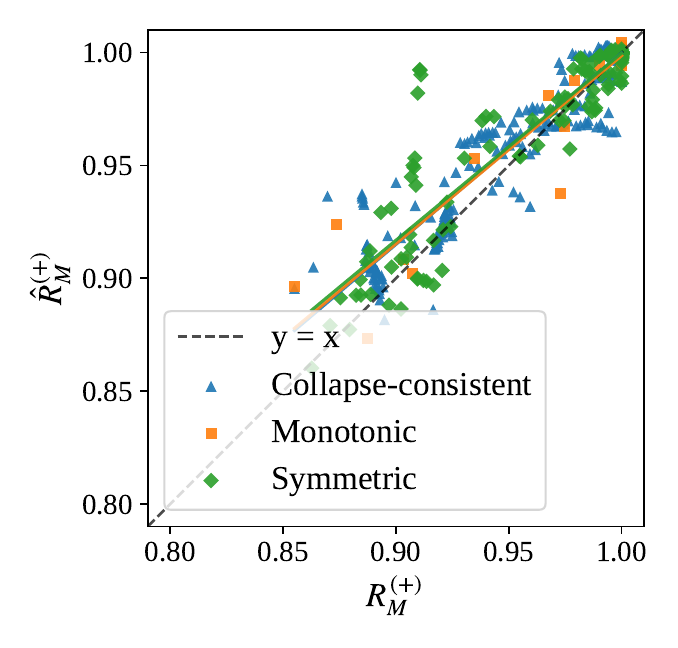}
        \caption{$R_{M}^{(+)}$}
    \end{subfigure}
    \begin{subfigure}[b]{0.4\textwidth}
        \centering
        \includegraphics[width=\textwidth]{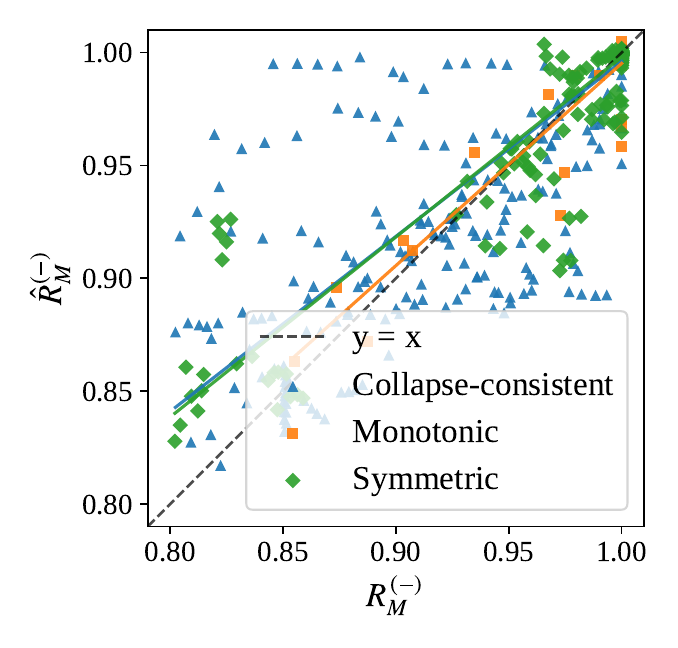}
        \caption{$R_{M}^{(-)}$}
    \end{subfigure}
    \caption{Predicted versus ground truth reserve capacities for positive and negative components. Points are grouped by loading protocol, and a separate linear fit is shown for each group.}
    \label{fig:pred_rc_vs_true_rc}
\end{figure}

Figure~\ref{fig:pred_rc_vs_true_rc} compares predicted and ground-truth reserve capacities grouped by loading protocol. For the positive reserve capacity $R_M^{(+)}$, the fitted slopes of the protocol-wise linear relations $\hat{R}_M^{(+)} = a R_M^{(+)} + b$ are $a=0.90$ (collapse-consistent), $0.80$ (monotonic), and $0.89$ (symmetric), with corresponding intercepts in the range $0.10$–$0.20$. For the negative component $R_M^{(-)}$, the slopes are highly consistent across protocols, with values $a=0.81$, $0.82$, and $0.82$, and nearly identical intercepts around $0.18$. These results indicate that the learned scaling between predicted and true reserve capacities is largely invariant to the applied loading history, particularly for the negative direction.

\begin{figure}
    \centering
    \begin{subfigure}[b]{0.4\textwidth}
        \centering
        \includegraphics[width=\textwidth]{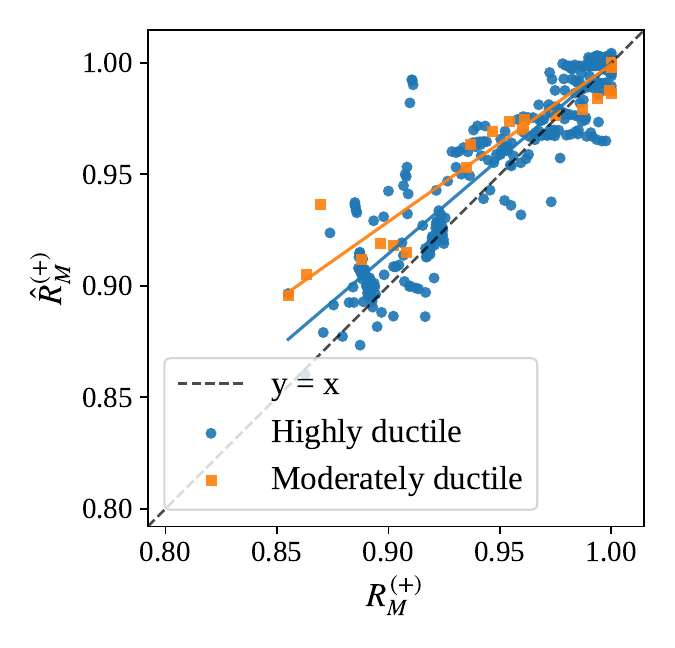}
        \caption{$R_{M}^{(+)}$}
    \end{subfigure}
    \begin{subfigure}[b]{0.4\textwidth}
        \centering
        \includegraphics[width=\textwidth]{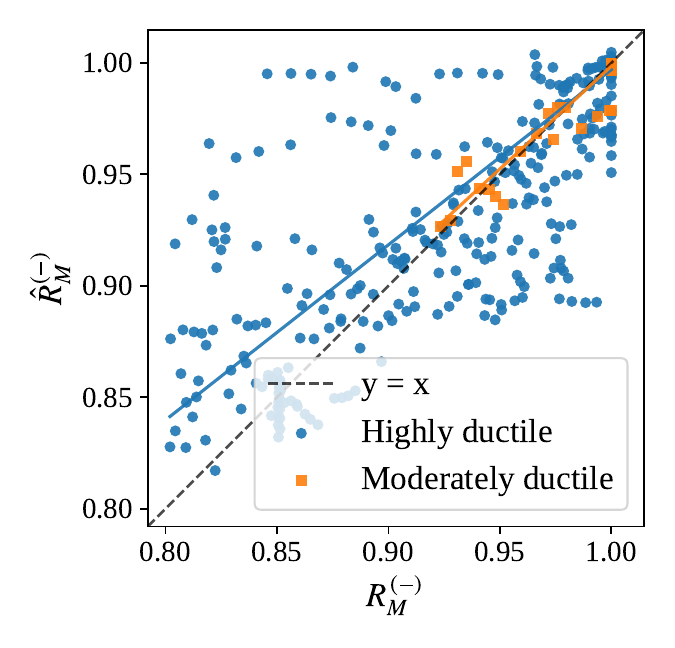}
        \caption{$R_{M}^{(-)}$}
    \end{subfigure}
    \caption{Predicted versus ground truth reserve capacities for positive and negative components. Points are grouped by slenderness groups, and a separate linear fit is shown for each group.}
    \label{fig:pred_rc_vs_true_rc_by_slenderness}
\end{figure}

A similar analysis is performed with respect to local slenderness ratio, grouping test beams into highly and moderately ductile according to AISC-341-22 \cite{AISC341-22} based on flange and web slenderness ratios (Figure~\ref{fig:pred_rc_vs_true_rc_by_slenderness}). For $R_M^{(+)}$, the fitted slopes are $a=0.91$ for highly ductile members and $0.77$ for moderately ductile members, while for $R_M^{(-)}$ the slopes are $a=0.82$ and $0.80$, respectively. The corresponding intercepts remain comparable across all cross section classifications. Overall, the relatively small variation in slopes across both loading protocols and cross-sectional slenderness ratios regimes suggests that local buckling governs the loss of reserve capacity of steel beams in a largely universal manner, with only weak dependence on the specific loading history or section proportions.

\section{Discussion} \label{sec:discussion}
The results demonstrate that most of the predictive information for reserve capacity of steel beams is contained in its actual geometry of the local buckling region. This becomes more evident when the geometry is represented through local curvature. Curvature directly captures the intensity and localization of flange and web deformations. The 26\% performance gain over raw coordinates indicates that mapping from local geometric curvature node features to reserve capacity is less distinct than the mapping from displacement node features. Physically, the above findings are consistent with mechanics first principles as the gradual loss of load carrying capacity of steel members is attributed to the onset and progression of nonlinear geometric instabilities \cite{galambos2008structural} conditioned that the behavior of these members is not controlled by fracture, which is outside the scope of the present work.

The competitive performance of the FNN baseline suggests that curvature-based features already capture much of the information needed to estimate reserve capacity. The benefit of graph-based learning becomes clearer when the sampling density changes: the FNN requires a fixed number of inputs, whereas GNNs can process the resulting graphs without retraining. This flexibility is relevant to point-cloud-based inspections, where consistent sampling cannot always be ensured. Among the evaluated architectures, GATv2 combines this flexibility with the lowest mean prediction error at the training resolution in both in-distribution and out-of-distribution tests, motivating its use in the subsequent analyses. The results across different numbers of cuts highlight a practical lower bound on the required sampling density. In particular, the poor performance on the graphs constructed with five cuts of the truncated beam segment indicates that the buckling pattern is not sufficiently resolved at this level. Consequently, essential geometric features are lost and cannot be reliably reconstructed by the model. In contrast, the nearly identical performance for 10 or 15 cuts within the buckled region suggests that this lower bound is already met at the training resolution. Once the buckling shape is sufficiently sampled, increasing the number of cuts provides only marginal additional information, thus leading to limited performance gains.

The graph construction procedure consists of interpolating the deformed geometry onto uniformly spaced nodes and defining local connections between adjacent nodes. Because each node has a bounded number of neighbors, both graph construction and message passing scale approximately linearly with the number of nodes. The graphs considered here contain 35--105 nodes, resulting in compact representations and modest inference requirements. The finite element simulations used to generate the training dataset constitute an offline data-generation step and are not required when applying the trained model to new point-cloud measurements.

The uncertainty analysis indicates that aleatoric uncertainty becomes dominant as the reserve capacity decreases. This suggests that different loading histories can lead to geometrically similar, yet not identical, residual strengths, implying an inherent ambiguity in inferring reserve capacity from the member's shape alone. Conversely, epistemic uncertainty remains relatively low, with only a modest increase observed at lower reserve capacities. This behavior indicates that the model is generally well-calibrated across the domain, and that additional data, particularly in highly damaged regimes, could further reduce the remaining epistemic uncertainty.

Finally, the model's performance is weakly dependent on the slenderness ratios or loading protocols, which implies that local buckling curvature itself becomes the primary determinant of reserve capacity. The modest accuracy degradation for out-of-distribution beam cross-sections confirms that the training distribution still matters, but the overall generalization indicates that local deformation is more important than the specific section type or loading history. This is an important finding considering the random nature of extreme events, such as earthquakes.

\section{Conclusions} \label{sec:conclusion}
This paper demonstrates that the reserve capacity of hot-rolled wide flange steel beams can be accurately predicted using only their deformed geometry in the post-buckling regime. By combining curvature-based geometric features with graph neural network architectures, we obtain prediction errors below 1\% of the initial reserve capacity. The key insight is that the local curvature of the deformed beam provides a compact yet highly informative representation of the severity of local buckling at the beam ends. A practical advantage of the proposed approach is its robustness to variations in sampling density, which is essential for real-world inspection scenarios where scan resolution is not controlled. At the same time, the observed degradation in performance at very low sampling densities establishes a lower bound on the required geometric resolution. This provides a quantitative guideline for acceptable measurement quality in field applications.

The uncertainty quantification framework produces well-calibrated confidence intervals, with a strong correlation between predicted uncertainty and actual prediction error. This enables the use of uncertainty estimates as actionable decision-support indicators: members with high reserve capacity and low uncertainty may be confidently identified as suitable for reuse, while cases with high uncertainty can be prioritized for further inspection.

Overall, the results demonstrate that detailed geometric information alone is sufficient for reliable, data-driven assessment of reserve capacity of steel beams under monotonic or cyclic loading. This paves the way for automated structural evaluation pipelines operating directly on point cloud data. 

Future research will focus on validation with real-world scan data, including measurement noise and occlusions, extension to other structural components, and the integration of geometric features with additional metadata to potentially reduce further uncertainty, particularly in highly damaged regimes.

\section{Acknowledgements}

This project was funded by the ENAC Flagship initiative at EPFL through the LASTING project and the Swiss National Science Foundation (SNSF) Grant 200021\_200461.

\clearpage

\section*{Notation}

\begin{longtable}{p{0.1\linewidth}p{0.70\linewidth}}
    \toprule
    \textbf{Symbol} & \textbf{Description} \\
    \midrule
    $d$ & Cross-sectional depth of the steel beam. \\
    $h$ & Fillet-to-fillet section depth. \\
    $b_{\rm f}$ & Flange width. \\
    $t_{\rm w}$ & Web thickness. \\
    $t_{\rm f}$ & Flange thickness. \\
    $L$ & Beam length. \\
    $L_{\rm C}$ & Length of the continuum finite element region. \\
    $\theta$ & Chord rotation. \\
    $\theta^{\rm C}$ & Cumulative chord rotation. \\
    $R_{\rm M}^{(+)}$ & Reserve capacity associated with positive chord rotation. \\
    $R_{\rm M}^{(-)}$ & Reserve capacity associated with negative chord rotation. \\
    $\hat{\cdot}$ & Predicted value of the corresponding quantity, produced by the trained model. \\
    $\mathrm{MAPE}^{(+)}$ & Mean absolute percentage error for positive reserve capacity. \\
    $\mathrm{MAPE}^{(-)}$ & Mean absolute percentage error for negative reserve capacity. \\
    $\mathrm{MAPE}_{c}$ & Mean of $\mathrm{MAPE}^{(+)}$ and $\mathrm{MAPE}^{(-)}$. \\
    $\mathcal{G}$ & Graph representation of a deformed beam state. \\
    $\mathcal{V}$ & Set of graph nodes. \\
    $\mathcal{E}$ & Set of graph edges. \\
    $\mathbf{f}_i$ & Input feature vector of node $i$. \\
    $\mathbf{H}$ & Matrix of node features or hidden node representations. \\
    $\mathbf{h}_i^{(l)}$ & Hidden representation of node $i$ at message-passing layer $l$. \\
    $\mathcal{N}(i)$ & Set of neighboring nodes of node $i$. \\
    $\mathbf{e}_{ij}$ & Edge feature associated with the edge between nodes $i$ and $j$. \\
    $\mathcal{F}$ & Learned graph-to-reserve-capacity mapping. \\
    $\kappa$ & Local geometric curvature. \\
    $\boldsymbol{\mu}_{\theta}(x)$ & Predictive mean of the reserve-capacity distribution. \\
    $\boldsymbol{\sigma}_{\theta}^{2}(x)$ & Predictive variance of the reserve-capacity distribution. \\
    $\mu^{(+)}$ & Predictive mean for the positive reserve capacity. \\
    $\mu^{(-)}$ & Predictive mean for the negative reserve capacity. \\
    $\sigma_{\rm ale}^{2}(x)$ & Aleatoric variance. \\
    $\sigma_{\rm epi}^{2}(x)$ & Epistemic variance. \\
    $\sigma_{\rm pred}^{2}(x)$ & Total predictive variance. \\
    $\mathcal{L}_{\rm NLL}$ & Gaussian negative log-likelihood loss. \\
    $\mathcal{M}_k$ & Ensemble member $k$. \\
    $\mu_k(x)$ & Predictive mean produced by ensemble member $k$. \\
    $\bar{\mu}(x)$ & Ensemble-averaged predictive mean. \\
    $\alpha$ & Miscoverage level in conformal prediction. \\
    $q_{\alpha}$ & Empirical conformal calibration quantile. \\
    \bottomrule
\end{longtable}

\appendix
\section{Experimental setup for comparison of the shape processing strategies}
\label{app:shape_processing_fnn}

This appendix documents the hyperparameters used in the baseline FNN experiment that compares different shape processing strategies. Table~\ref{tab:fnn_hparams} summarizes the main training hyperparameters.

\begin{table}
    \centering
    \caption{Training setup and hyperparameters for the FNN baseline used in the shape processing strategies comparison.}
    \label{tab:fnn_hparams}
    \begin{tabular}{ll}
        \toprule
        \textbf{Hyperparameter} & \textbf{Setting} \\
        \midrule
        Number of layers            & 3 \\
        Number of neurons in layer  & 1000 \\
        Activation function         & Rectified Linear Unit (ReLU) \\
        Loss function               & Mean squared error (MSE) \\
        Optimizer                   & Adam \cite{adam2014method} \\
        Learning rate               & $10^{-3}$ \\
        Batch size                  & All training samples \\
        Early stopping              & Patience of $20$ epochs without validation loss improvement \\
        Improvement threshold       & $10^{-9}$ \\
        Validation split            & $10\%$ of training data (per seed) \\
        Data standardization        & Standard Scaler \\
        Random seeds                & $\{0,1,2,3,4\}$ (separate runs per feature set) \\
        Evaluation metric           & MAPE$_c$ \\
        Test split                  & ID/OOD split \\
        \bottomrule
    \end{tabular}
\end{table}

\section{Experimental setup for GNNs evaluation} \label{app:gnn_comparison}

All models are trained under a unified supervised–regression protocol. Node features
$[\kappa, x, y, z]$ and edge attributes $\lVert \mathbf{d}_{ij}\rVert_2$ are standardized on the training graphs.
Models are optimized with Adam \cite{adam2014method} (learning rate $10^{-3}$, batch size 64).
Early stopping is applied using a 10\% validation split of the training data, with patience of 20 epochs,
based on the validation MSE. All GNN architectures use \emph{global attention pooling}
(GlobalAttention in PyTorch Geometric). For each architecture, results are reported as the mean and
standard deviation across five random seeds (42, 43, 44, 45, 46).

\begin{table}
\centering
\caption{Architectural hyperparameters of the benchmarked models. Here, $d_{\text{in}}$ denotes the input node feature dimension, $d_{\text{hid}}$ the hidden feature width inside message-passing layers (or the main hidden width for FNN), $L$ the number of message-passing layers, $H$ the number of attention heads, \text{Drop.} the dropout rate, and \text{Head} the hidden width of the final MLP regressor.}
\label{tab:hyperparams}
\begin{tabular}{lccccccc}
\toprule
Model & $d_{\text{in}}$ & $d_{\text{hid}}$ & L & H & Drop. & Head \\
\midrule
FNN  & $N_{\text{nodes}}\!\times\!4$ (flat) & 1000 & -- & -- & 0.0 & 1000 \\
\midrule
GCN  & 4 & 256 & 4  & -- & 0.2 & 256 \\
GCNII & 4 & 256 & 16 & -- & 0.2 & 256 \\
GIN  & 4 & 256 & 5  & -- & 0.2 & 256 \\
GATv2 & 4 & 256 & 4 & 8 & 0.2 & 256 \\
PNA  & 4 & 256 & 4 & -- & 0.2 & 256 \\
EGNN & 4 & 128 & 4 & -- & 0.1 & 256 \\
\bottomrule
\end{tabular}
\end{table}

\section{Coefficient of determination for the benchmarking experiments} \label{app:r2_benchmarks}

\begin{table}
    \centering
    \caption{Coefficient of determination ($R^2$), averaged over the positive and negative reserve-capacity predictions, for the benchmarking experiments. The mean and standard deviation are calculated across five runs.}
    \label{tab:r2_benchmarks}
    \begin{tabular}{c|c|c|c}
        \toprule
        \multirow{2}{*}{Model} & \multicolumn{3}{c}{$R^2$} \\
        \cmidrule(lr){2-4}
         & 5 section cuts & 10 section cuts & 15 section cuts \\
        \midrule
        \multicolumn{4}{c}{\textbf{In-distribution test beams selection}} \\
        \midrule
        FNN & N/A & $\mathbf{0.866 \pm 0.008}$ & N/A \\
        \midrule
        GCN & $0.478 \pm 0.058$ & $0.802 \pm 0.027$ & $0.750 \pm 0.125$ \\
        GCNII & $0.497 \pm 0.061$ & $0.813 \pm 0.023$ & $0.765 \pm 0.019$ \\
        GIN & $0.453 \pm 0.036$ & $0.803 \pm 0.044$ & $0.805 \pm 0.035$ \\
        GATv2 & $0.381 \pm 0.030$ & $\mathbf{0.822 \pm 0.019}$ & $\mathbf{0.832 \pm 0.012}$ \\
        PNA & $\mathbf{0.511 \pm 0.068}$ & $0.797 \pm 0.022$ & $0.803 \pm 0.026$ \\
        EGNN & $0.460 \pm 0.098$ & $0.761 \pm 0.037$ & $0.688 \pm 0.039$ \\
        \midrule
        \multicolumn{4}{c}{\textbf{Out-of-distribution test beams selection}} \\
        \midrule
        FNN & N/A & $0.569 \pm 0.055$ & N/A \\
        \midrule
        GCN & $0.373 \pm 0.127$ & $0.753 \pm 0.034$ & $0.668 \pm 0.058$ \\
        GCNII & $\mathbf{0.448 \pm 0.073}$ & $0.750 \pm 0.035$ & $0.294 \pm 0.251$ \\
        GIN & $0.272 \pm 0.090$ & $0.769 \pm 0.021$ & $0.693 \pm 0.071$ \\
        GATv2 & $0.310 \pm 0.074$ & $\mathbf{0.794 \pm 0.034}$ & $0.646 \pm 0.074$ \\
        PNA & $0.314 \pm 0.035$ & $0.738 \pm 0.031$ & $0.645 \pm 0.094$ \\
        EGNN & $0.406 \pm 0.057$ & $0.780 \pm 0.035$ & $\mathbf{0.714 \pm 0.071}$ \\
        \bottomrule
    \end{tabular}
\end{table}

\section{Optimal hyperparameter search for GATv2} \label{app:hyperparameters_search}

We optimized the GATv2 architecture using Optuna library \cite{optuna_2019} with a Tree-structured Parzen Estimator (TPE) sampler and early stopping based on validation $\text{MAPE}_c$. A total of 40 trials were executed. Table~\ref{tab:hyperparameter_search} summarizes both the explored search space and the optimal hyperparameters discovered.

\begin{table}
    \centering
    \caption{GATv2 hyperparameter search space and optimal values found by Optuna.}
    \label{tab:hyperparameter_search}
    \begin{tabular}{l c c}
        \toprule
        \textbf{Hyperparameter} & \textbf{Search Space} & \textbf{Optimal Value} \\
        \midrule
        Number of attention heads & $\{2,4,8\}$ & 8 \\
        Per-head dimension & $\{2,4,8,16,32\}$ & 8 \\
        Hidden dimension & $\text{heads} \times \text{per-head dim}$ & 64 \\
        Number of GNN layers & $\{2,3,4\}$ & 4 \\
        Edge-feature hidden dimension & $\{2,4,8,16,32\}$ & 16 \\
        Dropout probability & $\{0.0, 0.05, 0.10, \dots, 0.50\}$ & 0.15 \\
        Jumping Knowledge mode & $\{\text{last}, \text{max}, \text{concat}\}$ & concat \\
        Global pooling & $\{\text{attn}\}$ & attn \\
        Learning rate & $\text{LogUniform}(10^{-4}, 5 \times 10^{-3})$ & $1.2\times10^{-3}$ \\
        Weight decay & $\text{LogUniform}(10^{-6}, 10^{-2})$ & $3.5\times10^{-4}$ \\
        Batch size & $64$ & 64 \\
        Patience & $20$ & 20 \\
        \bottomrule
    \end{tabular}
\end{table}

\clearpage
\bibliographystyle{cas-model2-names}

\bibliography{cas-refs}

\end{document}